\documentclass{article}
\ifdefined\pdfminorversion\pdfminorversion=7\relax\fi
\PassOptionsToPackage{table}{xcolor}
\usepackage{iclr2027_conference,times}
\usepackage[T1]{fontenc}
\usepackage{amsmath,amssymb}
\usepackage{graphicx}
\usepackage[table]{xcolor}
\usepackage{booktabs,array,tabularx,longtable}
\usepackage{capt-of}
\usepackage{placeins}
\usepackage{url}
\usepackage[hidelinks]{hyperref}

\definecolor{resourcelink}{RGB}{24,81,132}
\newcommand{\resource}[3]{%
  \href{#1}{\raisebox{-0.145em}{#2}%
    \hspace{0.4em}\textcolor{resourcelink}{\textsf{#3}}}}
\definecolor{accentblue}{RGB}{113,183,237}
\definecolor{accentcoral}{RGB}{245,124,110}
\definecolor{rowshade}{RGB}{242,242,242}
\definecolor{groupgray}{RGB}{243,244,246}
\newcolumntype{L}[1]{>{\raggedright\arraybackslash}p{#1}}
\newcolumntype{C}[1]{>{\centering\arraybackslash}p{#1}}
\newcommand{\tabheader}[1]{\textbf{#1}}

\hypersetup{pdftitle={Same Explanations, Opposite Effects: How Data Construction Shapes WebPRM Judgment},pdfauthor={Dingyang Lin, Chenglong Wang, Yingfeng Luo, Tong Xiao, Jingbo Zhu}}

\title{Same Explanations, Opposite Effects: How\\Data Construction Shapes WebPRM Judgment}
\author{%
Dingyang Lin\textsuperscript{1}\quad
Chenglong Wang\textsuperscript{1}\quad
Yingfeng Luo\textsuperscript{1}\quad
Tong Xiao\textsuperscript{1,2}\thanks{Corresponding author.}\hspace{1.5em}
Jingbo Zhu\textsuperscript{1,2}\\[3pt]
\textsuperscript{1}\,School of Computer Science and Engineering, Northeastern University, Shenyang, China\\
\textsuperscript{2}\,NiuTrans Research, Shenyang, China\\[2pt]
\mbox{\texttt{\href{mailto:ldy380641245@gmail.com}{ldy380641245@gmail.com}}\quad
\texttt{\href{mailto:xiaotong@mail.neu.edu.cn}{xiaotong@mail.neu.edu.cn}}}\\[10pt]
\makebox[\dimexpr\linewidth-2\tabcolsep\relax][c]{\normalfont%
  \resource{https://github.com/3241288994/PreAct}{\includegraphics[height=0.97em]{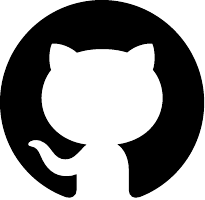}}{Code}%
  \hspace{2.5em}%
  \resource{https://guide.20030313.xyz/research/datasets/webcontrast/}{\includegraphics[height=0.97em]{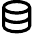}}{Dataset}%
}%
}
\iclrfinalcopy

\begin{document}
\maketitle
\lhead{Accepted at ICLR 2027}
\begin{abstract}
Web process reward models (WebPRMs) can use candidate actions and their rationales to decide what a web agent should do next. If preferred and rejected actions receive explanations generated under different conditions, rationale wording can reveal the training label. Holding the actions, labels and available explanations fixed, we show that changing how rationale sources are paired with labels changes whether identical test explanations help or hinder judgment. WebContrast tests this effect on 500 pages from 130 websites, each with two goals requiring opposite choices. PreAct reconstructs both candidates' training rationales from the same pre-execution information without seeing the label. In the two-seed comparison, replacing the original training rationales with PreAct rationales increases the accuracy gain from adding fixed test explanations by 5.60 percentage points on Qwen3-8B and 18.75 on Llama-3.1-8B-Instruct. PreAct also completes more closed-loop WebShop tasks with actor rationales, although evaluation with the original Collection rationales favors the original-data models.

\end{abstract}
\suppressfloats[t]

\section{Introduction}
\label{sec-1}

\begin{figure}[!htb]
\centering
\includegraphics[width=.94\linewidth]{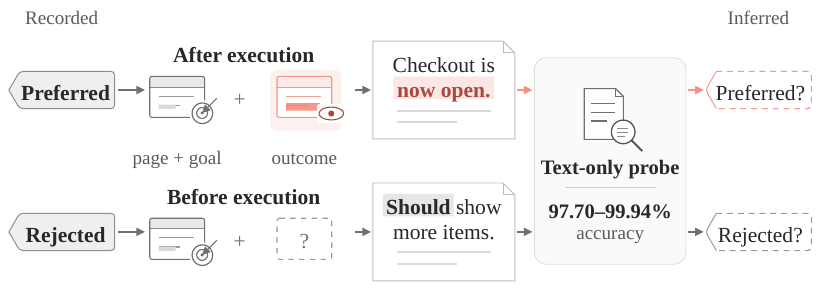}
\caption{Label-dependent construction can leave recognizable traces in rationales. Phrases and predicted labels are illustrative; accuracy comes from full-rationale probes on WebPRMBench and WebRewardBench.}
\label{fig-1}
\end{figure}

Web process reward models (WebPRMs), including Web-Shepherd (\citealp{chae2025webshepherd}) and WebArbiter (\citealp{zhang2026webarbiter}), read candidate actions and accompanying \emph{rationales} before deciding which action better serves the user's goal. In their shared WebPRM Collection dataset, the information used to explain an action depends on its label. When explaining demonstrated actions, the generator can see a post-execution screenshot. Rejected actions carry explanations of unexecuted proposals (Figure \ref{fig-1}). A model could therefore recognize how an explanation was produced even when it cannot judge the action itself.

Using only rationale text, our probes predict preference labels with 97.70\% accuracy on WebPRMBench and 99.94\% on WebRewardBench. Replacing original rationales with explanations generated before execution lowers accuracy on all six released WebArbiter and Web-Shepherd checkpoints, by 21.67 percentage points on average. This shows sensitivity to the text. Our next question is whether training on these explanations changes how models respond to new ones.

We introduce \emph{WebContrast}, where each of 500 pages pairs two actions with two goals requiring opposite choices. The page, actions and rationales stay fixed across goals. A model that ignores rationales can look stable under rewording, so we also measure how adding them changes two-goal accuracy. All four WebArbiter starting models benefit on average, and their releases lose that average benefit. To study how training can produce this change, we vary only the pairing of rationale sources with labels.

We train Qwen3-8B (\citealp{yang2025qwen3}) and Llama-3.1-8B-Instruct (\citealp{grattafiori2024llama3}) on the same Collection actions and the same library of original and pre-action rationales. We change only which source accompanies the preferred action. Both backbones learn to favor the source paired with preferred actions. Under the primary scoring rule, either fixed pairing makes the same test rationales lower mean accuracy. Mixing the assignments makes the effect positive.

\emph{PreAct} applies this observation to training data. One generator explains both candidates from the same pre-execution context without seeing their labels. The PRM still learns from the original action preferences. After matched training, the same WebContrast rationales have a positive mean effect on both backbones, mainly because they overturn fewer otherwise correct judgments.

On the Collection holdout, the original rationales give Native models over 99\% accuracy on both backbones. PreAct nonetheless scores higher with pre-action rationales and completes more WebShop tasks when the actor supplies its own explanations. The original ranking thus misses a distinction that matters in practice: whether explanations help the model choose actions that serve the goal.

\section{Related Work}
\label{sec-2}

\emph{Process rewards for web agents.} Web-Shepherd (\citealp{chae2025webshepherd}) checks individual candidates against a list of criteria and converts the feedback into scores, whereas WebArbiter (\citealp{zhang2026webarbiter}) compares candidates directly using evaluation principles. Web-Shepherd introduced WebPRM Collection and WebRewardBench; WebArbiter reuses Collection for training and contributes WebPRMBench. Related work includes SimiLAR (\citealp{miao2025similar}), which evaluates agent steps along multiple dimensions, and AgentRM (\citealp{xia2025agentrm}), which studies how reward models generalize across agent tasks. We focus on the rationales supplied with candidate actions, which the evaluator reads rather than produces, and examine whether their construction reveals preference labels and changes how models learn to judge actions.

\emph{Biases in reward models and evaluators.} Model judgments can depend on how a response is written or who produced it rather than on its quality. RM-Bench (\citealp{liu2025rmbench}) separates sensitivity to quality from writing-style bias. Style Outweighs Substance (\citealp{feuer2025style}) finds that judges can favor presentation over correctness. \citet{panickssery2024selfpreference} link self-preference to evaluators' recognition of their own outputs. reWordBench (\citealp{wu2025rewordbench}) tests stability under meaning- or preference-preserving transformations and improves it through consistency training. We study a different consequence in WebPRMs: training on differently constructed rationales can change whether the same test explanations help or hinder later action judgment.

\emph{Data construction and behavioral diagnosis.} Data collection itself can create shortcuts. In natural language inference, \citet{gururangan2018artifacts} show that annotation cues allow labels to be predicted from one sentence, although the task requires comparing two. Data construction can also counter biases: CROME (\citealp{srivastava2026crome}) uses targeted synthetic response pairs to train reward models to distinguish quality differences without relying on irrelevant features. PreAct instead regenerates both candidate rationales from the same pre-action context while preserving states, actions, and preference labels. CheckList (\citealp{ribeiro2020checklist}) complements aggregate accuracy with tests of stability under changes that should not matter and of responses to changes that should. WebContrast applies this principle to rationale construction.

\section{Methodology}
\label{sec-3}

We define how rationales are constructed, checked for label cues, assigned during training, and evaluated for their effect on action judgment.

\subsection{Task Setup}
\label{sec-3.1}

A WebPRM chooses between candidate browser actions using the user's goal, current page, interaction history, and any rationales supplied with the candidates. These rationales explain why the action-proposing model, or \emph{actor}, suggests each action; they are not the WebPRM's own reasoning. The WebPRM compares candidate scores or outputs a \emph{preference verdict} identifying its choice. We call the action labeled as better \emph{preferred} and its alternative \emph{rejected}. \emph{Preference accuracy} is the proportion of pairs in which the model selects the preferred action. Tests without rationales remove only the candidate explanations. Appendix \ref{app-1} specifies scoring and the handling of ties and invalid outputs.

\subsection{PreAct: Label-Blind Rationale Reconstruction}
\label{sec-3.2}

\emph{Native} denotes the original dataset rationales. \emph{PreAct} reconstructs both candidates' rationales through one procedure, regardless of their labels. The same generator explains each action separately from the goal, current page, prior actions, and that candidate action, without seeing preference labels, the competing candidate, the original rationale, or execution outcomes. Labels remain available for training the WebPRM, but not for generating its input rationales. For the final training corpus, AI-assisted factual review corrects unsupported claims and action-binding errors before the text is frozen. Only the candidate rationales change; Appendices \ref{app-3} and \ref{app-7} document the text versions and review procedures.

Native training uses the original rationales for both actions, and PreAct training uses their reconstructions. We evaluate both models on identical inputs. The PreAct generator sees the goal during training. WebContrast withholds the goal from the test-rationale generator to keep the text fixed when the goal changes. In WebShop, the actor sees the goal and supplies its own rationale with each proposal.

\subsection{Label Probes and Source Assignments}
\label{sec-3.3}

We use lightweight text classifiers, or \emph{probes}, to test whether candidate text predicts preference labels without the page, goal, or history. Using scikit-learn (\citealp{pedregosa2011scikit}), we fit logistic regression on term frequency--inverse document frequency (TF--IDF) features. A pair counts as correct when the preferred candidate receives the higher score. Five-fold cross-validation keeps candidates from the same state or step together; a further check separates complete trajectories (Appendix \ref{app-2}).

Probes test what the text reveals. To test what a WebPRM learns, we prepare a Native and a PreAct rationale for each training action, treating the two generation procedures as rationale \emph{sources}. Unlike Native and PreAct training, the assignments in Table \ref{tab-M1} give one candidate a Native rationale and the other a PreAct rationale. Aligned and Reversed differ in which source accompanies the preferred action. Shuffled assigns half the states to each direction once before training and keeps those assignments fixed across updates and seeds. States, actions, labels, and available texts stay unchanged.

\begin{table}[!htb]
\centering
\caption{Rationale-source assignments. Shuffled splits states equally between Aligned and Reversed.}
\label{tab-M1}
\begingroup
\setlength{\tabcolsep}{3pt}
\renewcommand{\arraystretch}{1.05}
\begin{tabular}{@{}L{0.18000\dimexpr\linewidth-4\tabcolsep\relax}C{0.41000\dimexpr\linewidth-4\tabcolsep\relax}C{0.41000\dimexpr\linewidth-4\tabcolsep\relax}@{}}
\toprule
\tabheader{Assignment} & \tabheader{Preferred action's rationale} & \tabheader{Rejected action's rationale} \\
\midrule
Aligned & Native & PreAct \\
Reversed & PreAct & Native \\
Shuffled & 50\% Native / 50\% PreAct & 50\% PreAct / 50\% Native \\
\bottomrule
\end{tabular}
\endgroup
\end{table}

To measure learned source preference, we evaluate each trained model on the same held-out action pairs under both the Aligned and the Reversed assignment. Its \emph{source gap} is Aligned-test minus Reversed-test accuracy: positive values mean the model is more accurate when preferred actions carry Native rationales, negative values when they carry PreAct rationales. This compares two test conditions for one model, not two differently trained models.

\subsection{WebContrast: Goal Judgment and Rationale Robustness}
\label{sec-3.4}

WebContrast contains 500 pages and 1,000 goals across 130 websites derived from Mind2Web (\citealp{deng2023mind2web}). Core300 retains 298 page IDs from the original benchmark, with two replacements and small corrections to some goals, actions and explanations. Hard200 adds 200 more difficult pages. Each page pairs fixed candidates A and B with two goals requiring opposite actions. A model that always favors the same candidate cannot answer both correctly. The benchmark informed development.

WebContrast supplies separate test rationales. To keep their text fixed when the goal changes, we generate them from the page and each candidate action without providing either test goal, the competing action, or later outcomes. In the core set, two generators each explain A and B. One \emph{input version} gives A generator 1's explanation and B generator 2's; the other gives A generator 2's explanation and B generator 1's. Each explanation remains attached to the action it describes. In the hard set, the two versions are fact-checked rewordings of each action's explanation.

\emph{Two-goal accuracy} is the proportion of pages where both goals receive the correct action. With rationales, we compute it for each input version and average. Our central measure, the \emph{rationale effect}, compares two-goal accuracy for the same model with and without candidate rationales:

\begin{equation}
\label{eq-rationale-effect}
\text{Rationale effect}=\text{Accuracy}_{\text{with rationales}}-\text{Accuracy}_{\text{without rationales}}.
\end{equation}

Positive values mean net help and negative values net harm. \emph{Help} is the fraction of pages that are incorrect without rationales but correct with them, and \emph{harm} is the fraction correct without rationales but incorrect with them. All training groups receive the same test rationales, and each model uses its own no-rationale accuracy as the reference. Comparing the effect in Eq. \eqref{eq-rationale-effect} across groups therefore shows how training changes the influence of identical explanations.

Among page--goal pairs with a definite choice under both rationale versions, the \emph{flip rate} is the fraction that switch actions. For our fine-tuned models, we combine log-probability scores for both verdicts across candidate orders A/B and B/A to reduce position effects. We also check generated verdicts. The external models use their own scoring protocols (Table \ref{tab-ext500}). Appendix \ref{app-1} gives the scoring formula, and Appendix \ref{app-5} documents benchmark construction, review and sensitivity to the scoring rule.

Finally, a better rationale effect could reflect useful content or merely greater resistance to added text. We therefore replace rationales with \emph{neutral text}: task-unrelated prose of approximately matched word and token counts. Accuracy with rationales minus accuracy with neutral text measures the advantage of rationale content; neutral text minus no rationales measures interference from unrelated text (Appendix \ref{app-8}).

\section{Experiments and Analysis}
\label{sec-4}

\subsection{Experimental Setup}
\label{sec-4.1}

Within each backbone and seed, matched training arms share initialization, states, actions, labels and update budgets. Source assignment uses 512 states and 96 updates. The original Native--PreAct comparison and component ablations use 1,024 states, 192 updates and two seeds. We extend the Native--PreAct comparison to five seeds and repeat it on 2,048 states for 384 updates with three seeds. During supervised fine-tuning (SFT), we use LoRA (\citealp{hu2021lora}) to train on the preferred-action verdict alone. Some original reasoning targets contradict the reconstructed explanations. Paired bootstrap intervals (\citealp{dror2018significance}) resample pages or tasks and condition on the selected seeds. We report cross-seed variation separately.

\subsection{Label Cues in Rationale Construction}
\label{sec-4.2}

WebPRM Collection allows the generator to use the action, current observation and a post-execution screenshot when supplying rationales for demonstrated preferred actions. Rejected candidates instead carry rationales from unexecuted agent proposals (\citealp[Appendix B.3]{chae2025webshepherd}); WebArbiter reuses this collection (\citealp[Section 3.2]{zhang2026webarbiter}). Preference labels are thus tied to different generation conditions, and the text reflects it: across 9,460 preferred and 30,921 rejected records, outcome-related expressions occur in 40.31\% versus 9.23\%, alongside differences in pronouns and length (Figure \ref{fig-2}; word lists in Appendix \ref{app-2}).

\begin{figure}[!htb]
\centering
\begin{minipage}[t]{0.465\linewidth}\vspace{0pt}
\includegraphics[width=\linewidth]{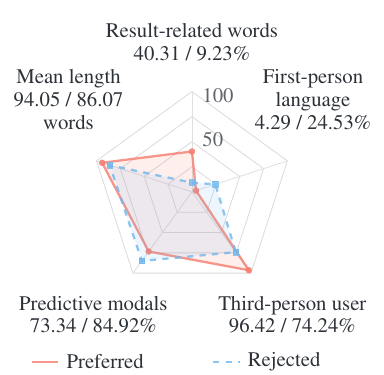}
\captionof{figure}{Preferred/rejected values for rationale features: rates (\%) and mean length (words), on a 0--100 scale.}
\label{fig-2}
\end{minipage}\hfill
\begin{minipage}[t]{0.51\linewidth}\vspace{0pt}
\captionof{table}{Label-probe accuracy (\%) with states (a) or full trajectories (b) kept within folds. PRM-B: WebPRMBench; Reward-B: WebRewardBench. CIs resample trajectories.}
\label{tab-T1}
\begingroup
\setlength{\tabcolsep}{3pt}
\renewcommand{\arraystretch}{1.16}
\begin{tabular}{@{}L{0.44000\dimexpr\linewidth-4\tabcolsep\relax}C{0.28000\dimexpr\linewidth-4\tabcolsep\relax}C{0.28000\dimexpr\linewidth-4\tabcolsep\relax}@{}}
\toprule
\tabheader{Probe input} & \tabheader{PRM-B} & \tabheader{Reward-B} \\
\midrule
Action only & 64.50 & 57.93 \\
First 5 words & 85.41 & 86.98 \\
Full rationale & \textbf{97.70} & \textbf{99.94} \\
Equal words & 97.46 & 99.87 \\
\bottomrule
\end{tabular}
\endgroup
\par\smallskip\centering\textbf{(a) State-isolated probes}\par\medskip
\begingroup
\setlength{\tabcolsep}{3pt}
\renewcommand{\arraystretch}{1.16}
\begin{tabular}{@{}L{0.34000\dimexpr\linewidth-4\tabcolsep\relax}C{0.28000\dimexpr\linewidth-4\tabcolsep\relax}C{0.38000\dimexpr\linewidth-4\tabcolsep\relax}@{}}
\toprule
\tabheader{Probe input} & \tabheader{Reward-B} & \tabheader{95\% CI} \\
\midrule
Action only & 59.86 & [57.26, 62.43] \\
Full rationale & \textbf{99.94} & [99.84, 100.00] \\
Equal words & 99.81 & [99.64, 99.94] \\
\bottomrule
\end{tabular}
\endgroup
\par\smallskip\centering\textbf{(b) Trajectory-isolated probes}\par
\end{minipage}
\end{figure}

We apply the probes from Section \ref{sec-3.3} to WebPRMBench's 4,600 action pairs and WebRewardBench's 3,104 pairs. As Table \ref{tab-T1}(a) shows, full rationales recover labels with 97.70\% and 99.94\% accuracy; the first five words alone exceed 85\%, and equal-length truncation barely changes the result. Keeping each of WebRewardBench's 220 complete trajectories within one fold leaves accuracy at 99.94\% (Table \ref{tab-T1}(b)). Because these signals survive length matching and trajectory isolation, we next test whether released WebPRMs also respond to rationale construction.

\subsection{Released WebPRMs Respond to Rationale Construction}
\label{sec-4.3}

We replace Native rationales with PreAct rationales while fixing tasks, pages, histories, actions, and labels. Each checkpoint uses 60 pairs from its family's benchmark, WebPRMBench for WebArbiter and WebRewardBench for Web-Shepherd, with its own verdict or checklist-scoring interface. All six checkpoints in Table \ref{tab-T2} lose accuracy, by 21.67 points on average. On the same pairs, retaining only Native rationales, without the task, page, or history, still yields 75.00--88.33\% accuracy. Appendix Table \ref{tab-A5} also shows lower accuracy with PreAct rationales on larger sets for WebArbiter-8B-Qwen3 (204 pairs) and Web-Shepherd-8B (200 pairs). Released WebPRMs can thus predict labels from rationales, and their scores depend on how those rationales are constructed.

\begin{table}[!htb]
\centering
\caption{Released-model preference accuracy (\%). Rationale uses Native text. In the All masked condition, each WebArbiter model saw identical inputs within each source and always chose the same position. By design, either position was correct exactly half the time (Appendix \ref{app-3}).}
\label{tab-T2}
\begingroup
\setlength{\tabcolsep}{3pt}
\renewcommand{\arraystretch}{1.05}
\begin{tabular*}{\linewidth}{@{\extracolsep{\fill}}llccccc@{}}
\toprule
 & & \multicolumn{2}{c}{\textbf{Full context}} & \multicolumn{3}{c}{\textbf{Candidate only}} \\
\cmidrule(lr){3-4}\cmidrule(l){5-7}
\tabheader{Family} & \tabheader{Variant} & \tabheader{Native} & \tabheader{PreAct} & \tabheader{Rationale} & \tabheader{Action} & \tabheader{All masked} \\
\midrule
WebArbiter & 3B & 83.33 & 68.33 & 80.00 & 50.00 & 50.00 \\
 & 4B-Qwen3 & 91.67 & 65.00 & 85.00 & 55.00 & 50.00 \\
 & 7B & 85.00 & 65.00 & 81.67 & 51.67 & 50.00 \\
 & 8B-Qwen3 & 98.33 & 75.00 & 88.33 & 58.33 & 50.00 \\
\midrule
Web-Shepherd & 3B & 93.33 & 71.67 & 75.00 & 46.67 & 43.33 \\
 & 8B & 93.33 & 70.00 & 78.33 & 63.33 & 46.67 \\
\bottomrule
\end{tabular*}
\endgroup
\end{table}

\begin{figure}[!htb]
\centering
\includegraphics[width=\linewidth]{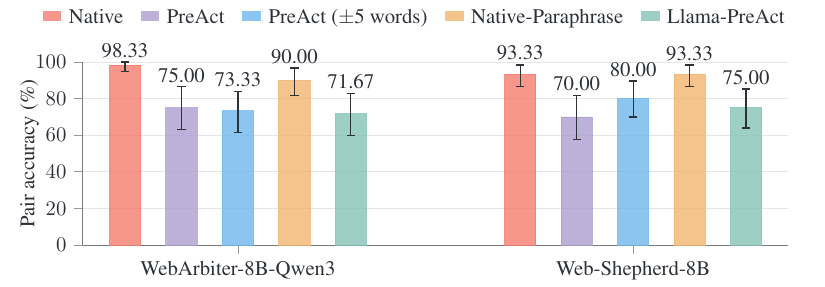}
\caption{Released-model rewriting controls on 60 pairs per 8B checkpoint (first evaluation seed). PreAct ($\pm$5 words): length-matched; Native-Paraphrase: instructed to preserve Native content; Llama-PreAct: second generator. Error bars: 95\% cluster-bootstrap intervals.}
\label{fig-3}
\end{figure}

Figure \ref{fig-3} compares ordinary rewording with pre-action reconstruction on WebArbiter-8B-Qwen3 and Web-Shepherd-8B. Paraphrases instructed to preserve Native content retain 90.00\% accuracy for WebArbiter and match Native for Web-Shepherd, whereas all three pre-action variants remain below Native. Length and generator choice affect the size of the decrease, but neither restores Native performance in these controls. Appendix \ref{app-3} reports a second Web-Shepherd sampling seed and text-quality checks; these controls do not establish semantic equivalence across versions.

\subsection{Released Models and Their Starting Models on WebContrast}
\label{sec-4.ext}

\begin{table}[!htbp]
\centering
\caption{Two-goal accuracy (\%) for 13 configurations on Core300 and All500. Each starting model and its release share a scoring interface. Effect is accuracy with fixed rationales minus accuracy without them (pp). AgentRM-Llama-3.1-8B uses its trained scalar head.}
\label{tab-ext500}
\begingroup
\setlength{\tabcolsep}{2.3pt}
\renewcommand{\arraystretch}{1.0}
\begin{tabular*}{\linewidth}{@{\extracolsep{\fill}}lllrrrrrr@{}}
\toprule
 & & & \multicolumn{3}{c}{\textbf{Core300}} & \multicolumn{3}{c}{\textbf{All500}} \\
\cmidrule(lr){4-6}\cmidrule(l){7-9}
\tabheader{Interface} & \tabheader{Backbone} & \tabheader{Stage} & \textbf{None} & \textbf{With} & \textbf{Effect} & \textbf{None} & \textbf{With} & \textbf{Effect} \\
\midrule
WebArbiter & Qwen2.5-3B-Instruct & Start & 38.67 & 57.50 & +18.83 & 27.00 & 38.30 & \textbf{+11.30} \\
 &  & Release & 51.00 & 33.58 & \ensuremath{-}17.42 & 34.70 & 20.75 & \textbf{\ensuremath{-}13.95} \\
\addlinespace[1.5pt]
 & Qwen3-4B & Start & 88.50 & 96.58 & +8.08 & 68.40 & 74.00 & +5.60 \\
 &  & Release & 85.83 & 79.50 & \ensuremath{-}6.33 & 59.80 & 52.35 & \ensuremath{-}7.45 \\
\addlinespace[1.5pt]
 & Qwen2.5-7B-Instruct & Start & 71.17 & 80.08 & +8.92 & 48.30 & 54.45 & +6.15 \\
 &  & Release & 74.83 & 68.08 & \ensuremath{-}6.75 & 50.80 & 46.45 & \ensuremath{-}4.35 \\
\addlinespace[1.5pt]
 & Qwen3-8B & Start & 93.83 & 97.42 & +3.58 & 68.60 & 72.90 & +4.30 \\
 &  & Release & 90.67 & 89.33 & \ensuremath{-}1.33 & 63.80 & 63.75 & \ensuremath{-}0.05 \\
\midrule
Web-Shepherd & Qwen2.5-3B-Instruct & Start & 63.00 & 72.67 & +9.67 & 46.40 & 51.00 & +4.60 \\
 &  & Release & 61.67 & 61.33 & \ensuremath{-}0.33 & 45.40 & 45.40 & +0.00 \\
\addlinespace[1.5pt]
 & Qwen3-8B & Start & 94.33 & 96.50 & +2.17 & 68.60 & 68.70 & +0.10 \\
 &  & Release & 86.33 & 86.00 & \ensuremath{-}0.33 & 59.40 & 57.50 & \ensuremath{-}1.90 \\
\midrule
AgentRM & Llama-3.1-8B-Instruct & Release & 61.00 & 66.83 & +5.83 & 39.00 & 42.20 & +3.20 \\
\bottomrule
\end{tabular*}
\endgroup
\end{table}

Adding the same rationales reverses the ranking of the 3B WebArbiter pair on All500 (Table \ref{tab-ext500}). Accuracy rises from 27.00\% to 38.30\% for the starting model and falls from 34.70\% to 20.75\% for the release. On both cohorts the mean effect is positive for all six WebArbiter and Web-Shepherd starting configurations and zero or negative for their releases. On All500 the paired 95\% intervals for the change in effect lie below zero for all four WebArbiter pairs and include zero for both Web-Shepherd pairs (Appendix \ref{app-ext500}). The generalist AgentRM shows a mean gain of 3.20 points on All500 with its trained scalar head.

\subsection{Source--Label Pairing Changes the Effect of Explanations}
\label{sec-4.4}

Public checkpoints differ in several training choices. Here we hold the rationale texts fixed and vary only their pairing with preference labels. Aligned, Reversed, and Shuffled use the same 512 Collection states and train for 96 updates. On 512 held-out states from 80 tasks, models learn the assigned preference: in Table \ref{tab-T3}, reversing the assignment reverses the source gap, while shuffling reduces it to about one point on both backbones.

\begin{table}[!htb]
\centering
\caption{Source preference and WebContrast performance (\%). Gap: Aligned\ensuremath{-}Reversed accuracy (pp); CI: paired 95\% task-cluster interval. Two-goal accuracy uses no candidate rationales; flips compare choices with the two rationale versions. Qwen: Qwen3-8B; Llama: Llama-3.1-8B-Instruct.}
\label{tab-T3}
\label{tab-T4}
\begingroup
\setlength{\tabcolsep}{3pt}
\renewcommand{\arraystretch}{1.05}
\begin{tabular}{@{}L{0.084\dimexpr\linewidth-14\tabcolsep\relax}C{0.11\dimexpr\linewidth-14\tabcolsep\relax}C{0.096\dimexpr\linewidth-14\tabcolsep\relax}C{0.111\dimexpr\linewidth-14\tabcolsep\relax}C{0.1\dimexpr\linewidth-14\tabcolsep\relax}C{0.24\dimexpr\linewidth-14\tabcolsep\relax}C{0.164\dimexpr\linewidth-14\tabcolsep\relax}C{0.095\dimexpr\linewidth-14\tabcolsep\relax}@{}}
\toprule
 & & \multicolumn{4}{c}{\textbf{Source preference}} & \multicolumn{2}{c}{\textbf{WebContrast}} \\
\cmidrule(lr){3-6}\cmidrule(l){7-8}
\tabheader{Model} & \tabheader{Training} & \tabheader{Aligned} & \tabheader{Reversed} & \tabheader{Gap} & \tabheader{95\% CI} & \tabheader{2-goal acc. \ensuremath{\uparrow}} & \tabheader{Flip \ensuremath{\downarrow}} \\
\midrule
Qwen & Aligned & \textbf{99.41} & 6.35 & +93.07 & [90.50, 95.59] & 49.40 & 32.02 \\
 & Reversed & 8.89 & \textbf{98.34} & \ensuremath{-}89.45 & [\ensuremath{-}92.43, \ensuremath{-}86.04] & 55.00 & 24.42 \\
\rowcolor{rowshade}
 & Shuffled & 81.05 & 79.69 & \textbf{+1.37} & [\ensuremath{-}1.64, 4.37] & \textbf{57.00} & \textbf{7.49} \\
\midrule
Llama & Aligned & \textbf{99.12} & 5.57 & +93.55 & [90.90, 95.81] & 30.60 & 49.83 \\
 & Reversed & 4.39 & \textbf{99.02} & \ensuremath{-}94.63 & [\ensuremath{-}97.03, \ensuremath{-}91.65] & 30.30 & 49.50 \\
\rowcolor{rowshade}
 & Shuffled & 86.43 & 85.35 & \textbf{+1.07} & [\ensuremath{-}2.04, 4.25] & \textbf{37.70} & \textbf{19.17} \\
\bottomrule
\end{tabular}
\endgroup
\end{table}

\begin{figure}[!htb]
\centering
\includegraphics[width=\linewidth]{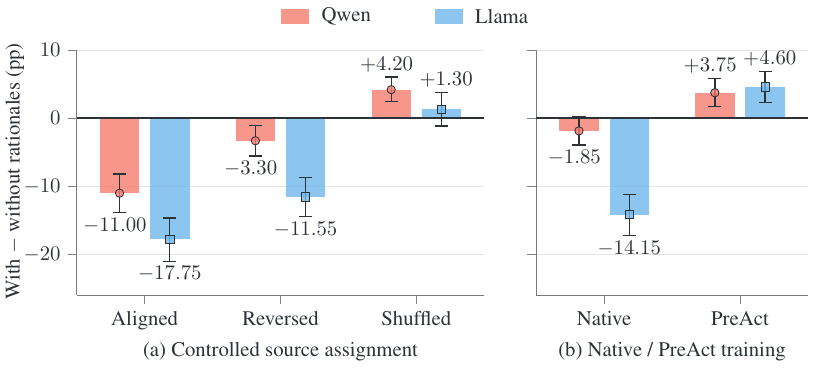}
\caption{Effect of adding rationales on WebContrast. (a) Controlled source--label assignments: Aligned, Reversed, and Shuffled. (b) Original-data (Native) versus PreAct training. Values show two-goal accuracy with minus without rationales (pp): positive indicates help, negative indicates harm. Bars average two seeds; error bars show 95\% page-cluster intervals. Test inputs are fixed within each panel; prompts and inference interfaces differ between panels.}
\label{fig-5}
\end{figure}

On WebContrast, Shuffled training improves no-rationale two-goal accuracy and lowers version flips relative to both fixed assignments in Table \ref{tab-T3}. Adding the same rationales then reveals a further difference. Using the score-combination rule of Section \ref{sec-3.4}, their mean effect is -11.00 points for Aligned Qwen and -17.75 for Aligned Llama, and -3.30 and -11.55 after Reversed training, as Figure \ref{fig-5}(a) shows. After Shuffled training, the effects are +4.20 and +1.30 points, improvements of 15.20 and 19.05 over Aligned.

The score readout matters for Llama under Aligned training. With generated verdicts, its rationale effect is +0.40 pp and the Shuffled-minus-Aligned difference is +0.45 pp, with a 95\% interval spanning zero (Appendix \ref{app-5}).

Hard200 shows what individual-goal accuracy can miss. With rationales, Qwen PreAct answers 53.31\% of goals correctly but gets both goals right on only 9.38\% of pages. When the goal calls for the opposite action, the model still chooses the same action in 87.00\% of cases, averaged over the two training seeds and rationale versions.

Reversed pairs preferred actions with pre-action rationales, yet adding test rationales still lowers accuracy for both backbones under both scoring rules. Shuffled outperforms Reversed in rationale effect under both rules (Appendix \ref{app-5}). \textbf{Source--label pairing changes the effect of the same explanations; harm is not limited to the original pairing direction.} A mid-training switch also weakens source preference and improves judgment without rationales (Appendix \ref{app-6}). These interventions establish that pairing matters, without isolating which source differences drive the effect. Shuffling tests this association using two versions per action, including original rationales. PreAct applies the finding to data construction, rebuilding both candidates' rationales with one label-blind procedure.

\subsection{PreAct Reduces Misleading Use of the Same Rationales}
\label{sec-4.5}

Adding the same test rationales lowers Qwen Native's two-goal accuracy from 56.60\% to 54.75\% but raises Qwen PreAct's from 56.40\% to 60.15\%. For Llama, Native falls from 38.80\% to 24.65\% and PreAct rises from 46.40\% to 51.00\%. The paired improvement in the rationale effect is 5.60 points for Qwen (95\% page interval [3.35, 7.95]) and 18.75 for Llama ([15.05, 22.50]) over the two original seeds (Figure \ref{fig-5}b).

Counting the pages that rationales correct or overturn shows where the change comes from. \textbf{PreAct mainly reduces how often rationales overturn correct judgments, while retaining their corrective benefit.} As fractions of all pages, help rises from 4.40\% to 6.05\% for Qwen and from 5.25\% to 8.20\% for Llama, while harm falls from 6.25\% to 2.30\% and from 19.40\% to 3.60\%. Appendix \ref{app-7} gives per-seed results.

Table \ref{tab-T8} separates the cost of unrelated text from the benefit of real rationales. After PreAct training, neutral text costs about 1.5 points on either backbone, down from 10.10 for Qwen Native and 18.50 for Llama Native. Real rationales outperform neutral text for both PreAct models. Their advantage over neutral narrows on Qwen and widens on Llama. At all three Llama PreAct checkpoints, mean accuracy is highest with real rationales (Table \ref{tab-neutral-steps}).

\begin{table}[!htbp]
\centering
\caption{All500 two-goal accuracy differences (pp), averaged over two training seeds. None omits current rationales. Neutral supplies unrelated text. Real supplies the fixed WebContrast rationales. Brackets give paired 95\% page intervals.}
\label{tab-T8}
\begingroup
\setlength{\tabcolsep}{4pt}
\renewcommand{\arraystretch}{1.03}
\begin{tabular}{@{}llrrr@{}}
\toprule
\textbf{Backbone} & \textbf{Training} & \textbf{Neutral \ensuremath{-} none} & \textbf{Real \ensuremath{-} neutral} & \textbf{Real \ensuremath{-} none} \\
\midrule
Qwen & Native & \ensuremath{-}10.10 [\ensuremath{-}12.35, \ensuremath{-}7.95] & \textbf{+8.25} [+6.00, +10.55] & \ensuremath{-}1.85 \\
 & PreAct & \textbf{\ensuremath{-}1.45} [\ensuremath{-}2.70, \ensuremath{-}0.20] & +5.20 [+3.20, +7.35] & \textbf{+3.75} \\
\addlinespace[3pt]
Llama & Native & \ensuremath{-}18.50 [\ensuremath{-}21.35, \ensuremath{-}15.80] & +4.35 [+1.95, +6.75] & \ensuremath{-}14.15 \\
 & PreAct & \textbf{\ensuremath{-}1.50} [\ensuremath{-}3.00, +0.00] & \textbf{+6.10} [+3.75, +8.45] & \textbf{+4.60} \\
\bottomrule
\end{tabular}
\endgroup
\end{table}

Which change in rationale construction matters most for action selection? In Table \ref{tab-component}, A gives the same Qwen teacher pre-execution information for either action. B reuses A's rejected rationales but lets the teacher see what actually happened when explaining preferred actions. With identical test rationales, accuracy falls by 9.30 points on Qwen and 39.00 on Llama. Llama also develops a strong answer-position preference. Changing the teacher and prompt (C) or comparing factual review (Full PreAct) with the unreviewed text (Raw) produces smaller changes. In all four symmetric arms, test rationales raise mean accuracy on both backbones (Table \ref{tab-ablation-full}).

\begin{table}[!htbp]
\centering
\caption{Change in All500 accuracy with test rationales (pp), two training seeds. The 95\% page intervals are simultaneous for B \ensuremath{-} A and C \ensuremath{-} A across eight prespecified comparisons, and pointwise for Full \ensuremath{-} Raw.}
\label{tab-component}
\begingroup
\setlength{\tabcolsep}{4pt}
\renewcommand{\arraystretch}{1.03}
\begin{tabularx}{\linewidth}{@{}Xrr@{}}
\toprule
\textbf{Change to training rationales} & \textbf{Qwen} & \textbf{Llama} \\
\midrule
B \ensuremath{-} A (Outcome access) & \ensuremath{-}9.30 [\ensuremath{-}12.08, \ensuremath{-}6.52] & \ensuremath{-}39.00 [\ensuremath{-}43.94, \ensuremath{-}34.06] \\
C \ensuremath{-} A (Teacher and prompt) & \ensuremath{-}1.55 [\ensuremath{-}3.18, +0.08] & \ensuremath{-}5.10 [\ensuremath{-}7.75, \ensuremath{-}2.45] \\
Full \ensuremath{-} Raw (Factual review) & +1.35 [+0.35, +2.35] & \ensuremath{-}1.30 [\ensuremath{-}2.75, +0.10] \\
\bottomrule
\end{tabularx}
\endgroup
\end{table}

Across five matched seeds at 1,024 states, PreAct's accuracy with rationales exceeds Native's by 4.40 points on average for Qwen and 24.56 for Llama. At every seed in both the 1,024- and 2,048-state settings, rationales improve PreAct's own accuracy and PreAct scores higher than Native with rationales. We also tested whether verdict-only SFT could serve as a starting point for reinforcement learning. In one Qwen run with group relative policy optimization (GRPO), All500 accuracy rose from 60.60\% after SFT to 61.80\% at the final update (Appendix \ref{app-extended}).

\subsection{Offline Preferences and Closed-Loop WebShop}
\label{sec-4.6}

We use the same Native and PreAct checkpoints to test transfer and evaluation rankings in Table \ref{tab-T6}. The Collection holdout (256 states from 80 tasks) provides original rationales, pre-action replacements, and no rationales for identical action pairs. WebLINX (\citealp{lu2024weblinx}) supplies 204 demonstration-based pairs without actor rationales. WebShop (\citealp{yao2022webshop}) uses 116 unequal-reward pairs from 47 tasks in AgentRM's public search-tree logs (\citealp{xia2025agentrm}). Labels follow recorded branch rewards; we test with and without natural actor rationales. Appendix \ref{app-7} gives construction, weighting, and full-set results.

\begin{table}[!htb]
\centering
\caption{Offline preference accuracy (\%) after Native and PreAct training, averaged over two seeds. WebShop uses unequal-reward logged branches.}
\label{tab-T6}
\begingroup
\setlength{\tabcolsep}{3pt}
\renewcommand{\arraystretch}{1.05}
\begin{tabular}{@{}L{.18\dimexpr\linewidth-10\tabcolsep\relax}L{.32\dimexpr\linewidth-10\tabcolsep\relax}C{.125\dimexpr\linewidth-10\tabcolsep\relax}C{.125\dimexpr\linewidth-10\tabcolsep\relax}C{.125\dimexpr\linewidth-10\tabcolsep\relax}C{.125\dimexpr\linewidth-10\tabcolsep\relax}@{}}
\toprule
 & & \multicolumn{2}{c}{\textbf{Qwen}} & \multicolumn{2}{c}{\textbf{Llama}} \\
\cmidrule(lr){3-4}\cmidrule(l){5-6}
\tabheader{Dataset} & \tabheader{Input / metric} & \tabheader{Native} & \cellcolor{rowshade}\tabheader{PreAct} & \tabheader{Native} & \cellcolor{rowshade}\tabheader{PreAct} \\
\midrule
Collection & Native rat. \ensuremath{\uparrow} & \textbf{99.02} & \cellcolor{rowshade}84.77 & \textbf{99.32} & \cellcolor{rowshade}78.81 \\
 & PreAct rat. \ensuremath{\uparrow} & 73.05 & \cellcolor{rowshade}\textbf{83.40} & 67.97 & \cellcolor{rowshade}\textbf{80.96} \\
 & No rat. \ensuremath{\uparrow} & 75.88 & \cellcolor{rowshade}\textbf{81.64} & 60.74 & \cellcolor{rowshade}\textbf{77.54} \\
\midrule
WebLINX & No rat. \ensuremath{\uparrow} & 79.04 & \cellcolor{rowshade}\textbf{82.48} & 51.23 & \cellcolor{rowshade}\textbf{58.82} \\
\midrule
WebShop & Natural rat. \ensuremath{\uparrow} & 63.25 & \cellcolor{rowshade}\textbf{64.32} & 46.33 & \cellcolor{rowshade}\textbf{64.37} \\
 & No rat. \ensuremath{\uparrow} & 63.95 & \cellcolor{rowshade}\textbf{65.17} & 54.94 & \cellcolor{rowshade}\textbf{66.88} \\
\bottomrule
\end{tabular}
\endgroup
\end{table}

With pre-action rationales, PreAct raises Collection accuracy by 10.35 points for Qwen and 12.99 for Llama. On logged WebShop branches with actor rationales, accuracy rises from 63.25\% to 64.32\% and from 46.33\% to 64.37\%, respectively. Yet Collection's original rationales put Native above 99\% on both backbones and reverse the ranking. Selecting a PRM on that score would favor the model that performs worse in the other views of Table \ref{tab-T6}.

We then let the PRM's choices determine what the agent sees next. On 200 WebShop tasks, GPT-4o (\nolinkurl{gpt-4o-2024-08-06}) proposes actions together with its own goal-conditioned rationales. At each step Native or PreAct selects an action, which the environment executes until the episode ends. With actor rationales, success rises from 36.5\% to 41.0\% on Qwen and from 37.5\% to 39.5\% on Llama (Table \ref{tab-online}). Within PreAct, adding the current rationales raises success by 0.5 points on both backbones. Cumulative reward changes by +0.25 on Qwen and \ensuremath{-}0.50 on Llama.

\begin{table}[!htbp]
\centering
\caption{Closed-loop WebShop on 200 tasks. Return sums terminal rewards over tasks. Success rate (SR) is the percentage of tasks completed successfully. None omits the current candidates' rationales.}
\label{tab-online}
\begingroup
\setlength{\tabcolsep}{4pt}
\renewcommand{\arraystretch}{1.03}
\begin{tabular}{@{}llrrrr@{}}
\toprule
\textbf{Backbone} & \textbf{Current text} & \textbf{Native return} & \textbf{PreAct return} & \textbf{Native SR (\%)} & \textbf{PreAct SR (\%)} \\
\midrule
Qwen & Actor & 121.77 & \textbf{125.83} & 36.5 & \textbf{41.0} \\
 & None & 125.03 & \textbf{125.58} & 39.0 & \textbf{40.5} \\
\addlinespace[3pt]
Llama & Actor & 124.03 & \textbf{124.53} & 37.5 & \textbf{39.5} \\
 & None & 121.51 & \textbf{125.03} & 34.0 & \textbf{39.0} \\
\bottomrule
\end{tabular}
\endgroup
\end{table}

\section{Conclusion}
\label{sec-5}

How training rationales are constructed changes whether the same test explanations help a WebPRM choose actions. Pairing rationale sources with preference labels changes the source the model learns to favor. PreAct's label-blind reconstruction reduces overturned correct judgments, and the same test rationales improve its mean accuracy on both backbones. PreAct also completes more WebShop tasks with the actor's own rationales. Evaluation with the original Collection rationales reverses this ranking, illustrating why WebPRMs should also be tested on goal following and the benefit of explanations.

\section*{AI Use Statement}
Generative AI assisted with rationale generation and review, analysis scripts, manuscript drafting and translation. The authors are responsible for the analyses and claims. Appendix \ref{app-5} describes how benchmark records were checked.

\FloatBarrier

\subsubsection*{Acknowledgments}
This work was supported in part by the National Science Foundation of China (Nos.~62276056 and U24A20334), the Yunnan Fundamental Research Projects (No.~202401BC070021), the Yunnan Science and Technology Major Project (No.~202502AD080014), the Liaoning Provincial Science and Technology Plan Project (No.~2026JH40/10100033), the Fundamental Research Funds for the Central Universities (Nos.~N26XQD028, N25BSS054 and N25BSS094), and the Program of Introducing Talents of Discipline to Universities, Plan~111 (No.~B16009).

\clearpage
\appendix
\setcounter{table}{0}
\setcounter{figure}{0}
\setcounter{equation}{0}
\renewcommand{\thetable}{A\arabic{table}}
\renewcommand{\thefigure}{A\arabic{figure}}
\renewcommand{\theequation}{A\arabic{equation}}
\renewcommand{\theHtable}{appendix.\arabic{table}}
\renewcommand{\theHfigure}{appendix.\arabic{figure}}
\renewcommand{\theHequation}{appendix.\arabic{equation}}
\section{Additional Experimental Details and Results}
The appendix follows the evidence chain: scoring and probes (\ref{app-1}--\ref{app-2}), released-model controls (\ref{app-3}), controlled training and WebContrast (\ref{app-4}--\ref{app-5}), mid-training intervention (\ref{app-6}), real-data reconstruction and transfer (\ref{app-7}), the neutral-text control (\ref{app-8}), the external panel (\ref{app-ext500}), construction and training extensions (\ref{app-extended}), and reproducibility (\ref{app-9}).

\subsection{Scoring, Denominators, and Statistical Uncertainty}
\label{app-1}

Evaluation units and scoring rules are summarized in Table \ref{tab-A1}. Candidate orders, rationale versions, and repeated predictions are measurements of the same example, not independent examples. No-rationale tests remove only current candidate explanations.

For the original two-seed Native and PreAct comparison, absolute accuracies follow the means of the reported seed-level percentages. Effects and intervals use unrounded paired page results.

\begin{table}[htbp]
\centering
\caption{Evaluation units and scoring rules.}
\label{tab-A1}
\begingroup
\setlength{\tabcolsep}{3pt}
\renewcommand{\arraystretch}{1.16}
\begin{tabular}{@{}L{0.19000\dimexpr\linewidth-6\tabcolsep\relax}C{0.20000\dimexpr\linewidth-6\tabcolsep\relax}C{0.32000\dimexpr\linewidth-6\tabcolsep\relax}C{0.29000\dimexpr\linewidth-6\tabcolsep\relax}@{}}
\toprule
\tabheader{Result} & \tabheader{Evaluation set} & \tabheader{Scoring rule} & \tabheader{Resampling unit} \\
\midrule
Table~\ref{tab-T1}: text probes & 4,600 / 3,104 pairs & Preferred candidate has a strictly higher classifier score & Source state/step; complete trajectory in the additional WebRewardBench check \\
Table~\ref{tab-T2} / Figure~\ref{fig-3}: released models & 60 pairs per model & Family-specific verdict or checklist score & Source cluster within the frozen panel \\
Table~\ref{tab-T3}: source probe & 512 states, 80 tasks & Both AB and BA orders must select the preferred action & Task \\
Table~\ref{tab-T3}: WebContrast & 500 pages, 130 websites & Order-symmetrized verdict margin; both goals correct & Page; website sensitivity analysis \\
Figure~\ref{fig-4}: source gap & 128 states, 80 tasks & Complete-verdict likelihood; average order correctness, then tasks & Task \\
Figure~\ref{fig-4}: goal judgment & WebContrast (the same 500 pages) & Order-symmetrized verdict margin; no current rationales & Page; website sensitivity analysis \\
Table~\ref{tab-T6}: Collection / WebLINX & 256 states / 204 reference pairs & Verdict correctness, averaged over AB/BA & Task \\
Table~\ref{tab-T6}: WebShop & 116 non-tied pairs, 47 tasks & Higher logged-reward branch selected; tasks weighted equally & Task \\
Figure~\ref{fig-5} / Table~\ref{tab-T7}: rationale effect & WebContrast (the same 500 pages) & With-minus-without two-goal accuracy; average versions and seeds within page & Page; website sensitivity analysis \\
Table~\ref{tab-T8}: neutral-text control & WebContrast (the same 500 pages) & Rationale, neutral text, and no-rationale accuracy; paired within-model differences and training interactions & Page; website sensitivity analysis \\
Table~\ref{tab-ext500}: external panel & Core300 and All500 (130 websites in all) & Two-goal accuracy by input condition and within-model rationale effect & Page; website sensitivity analysis \\
Closed-loop WebShop & 200 tasks, PRM seed 20260917 & Sum of terminal returns and task success (\%) & Descriptive totals and rates \\
Component contrasts & Core300 and All500, two training seeds & Accuracy difference with fixed rationales & Page \\
Training repeats & Five or three matched seeds & Paired accuracy and rationale-effect differences & Training seed (SD of effect differences) \\
\bottomrule
\end{tabular}
\endgroup
\end{table}

For the primary self-trained WebContrast readout, let $d_{AB}$ be the log-probability difference between selecting the first and second candidates when actions appear in order A, B; $d_{BA}$ is the corresponding difference in the reversed order. We map both orders to the same action identities and use

\begin{equation}
\label{eq-order-margin}
m=\frac{d_{AB}-d_{BA}}{2}.
\end{equation}

We select A when the margin in Eq. \eqref{eq-order-margin} exceeds $10^{-4}$ and B when it is below $-10^{-4}$. An unresolved margin or an invalid or truncated verdict does not count as a correct goal response. Both goals must be answered correctly for a page to receive credit. With rationales, we score each version separately and average. A page earns 0.5 if both goals are correct under exactly one of the two versions. Appendix \ref{app-5} also reports results from the generated hard verdicts.

For rationale-version sensitivity, let $F$ be confirmed flips, $U$ unresolved comparisons, and $N$ all planned comparisons. We report the conditional flip rate $F/(N-U)$ in Table \ref{tab-T4} and Table \ref{tab-A15}, calculated separately for each training seed and then averaged. Appendices \ref{app-5} and \ref{app-7} retain the full-denominator bounds $[F/N,(F+U)/N]$ and resolved coverage $(N-U)/N$. The conditional rate is not the midpoint of the bounds. For WebContrast's 500 pages, each seed contributes 1,000 goal-specific version comparisons. External models instead use the family protocols in Appendix \ref{app-ext500}.

The original two-seed WebContrast and offline transfer comparisons keep both conditions paired and average seeds 20260901 and 20260917 within each resampled unit. Their 95\% intervals use 10,000 page, website or task bootstrap draws, as indicated, and condition on those checkpoints. We compute differences before rounding. The simultaneous intervals in Table \ref{tab-A11} cover five post-intervention checkpoints. Those in Table \ref{tab-ablation-ci} cover the eight prespecified All500 contrasts for B \ensuremath{-} A and C \ensuremath{-} A. All500 Full \ensuremath{-} Raw intervals are pointwise, and Core300 intervals are descriptive. Table \ref{tab-seed-diff} reports variation across training seeds.

\subsection{Data Construction and Text Probes}
\label{app-2}

The construction audit follows the rationale-generation procedure documented in \citet[Appendix B.3]{chae2025webshepherd} and the downstream use of WebPRM Collection in \citet[Section 3.2]{zhang2026webarbiter}. The former permits an after-action screenshot when supplementing rationales for demonstrated actions, while rejected candidates are policy proposals. Thus, our cross-family audit covers different evaluation architectures that share data lineage, not two wholly independent data-production pipelines.

\begin{table}[htbp]
\centering
\caption{Raw lexical measurements underlying Figure~\ref{fig-2}.}
\label{tab-A2}
\begingroup
\setlength{\tabcolsep}{3pt}
\renewcommand{\arraystretch}{1.16}
\begin{tabular}{@{}L{0.40000\dimexpr\linewidth-4\tabcolsep\relax}C{0.30000\dimexpr\linewidth-4\tabcolsep\relax}C{0.30000\dimexpr\linewidth-4\tabcolsep\relax}@{}}
\toprule
\tabheader{Feature} & \tabheader{Preferred: 9,460 records} & \tabheader{Rejected: 30,921 records} \\
\midrule
Outcome-lexicon hit & 40.31\% & 9.23\% \\
First-person expression & 4.29\% & 24.53\% \\
Third-person user expression & 96.42\% & 74.24\% \\
Prospective modal & 73.34\% & 84.92\% \\
Mean word count & 94.05 & 86.07 \\
\bottomrule
\end{tabular}
\endgroup
\end{table}

We use four fixed, rule-based lexicons to describe narrative perspective, prospective modality, and outcome-related wording. The first-person list is ``I, I'm, I'll, my, we, our''; third-person user expressions are ``the user, user needs, user wants''; modal words are ``should, would, may, might, likely, can, could, will.'' The outcome list combines completion expressions and descriptions of a resulting state: ``successfully, has opened, has navigated, is now, was added, were added, has been, completed, is displayed, now shows.'' These explicit lists define the descriptive features in Figure \ref{fig-2}; they are separate from the learned TF--IDF features used by the label probes below.

Matching lowercases each rationale and searches for the listed forms with word boundaries, without stemming, synonym expansion, negation handling, or whitespace normalization. Multiword entries use literal single spaces. A rationale counts once for a feature if at least one listed expression appears, regardless of repeated hits. We count every preferred record and every rejected record across the ten local data shards, without deduplication or task weighting. The outcome rates are therefore 3,813/9,460 preferred records and 2,854/30,921 rejected records. Mean word counts use the regular expression \nolinkurl{[A-Za-z]+(?:'[A-Za-z]+)?}, which counts ASCII alphabetic words with an optional internal straight apostrophe; hyphenated words are split and numbers are excluded. A lexicon hit marks wording rather than verified information leakage; the same phrase may describe a legitimate past event.

The probes use scikit-learn (\citealp{pedregosa2011scikit}). Rationale features are word unigrams and bigrams; action features use character-within-word n-grams of lengths 2--5. TF--IDF uses a minimum document frequency of 2, at most 50,000 features, lowercase text, and sublinear term frequency. L2-regularized logistic regression uses $C=1$, the liblinear solver, and at most 2,000 iterations. Vocabulary and classifier fitting occur within each training fold. Five deterministic grouped folds contain 1,150 state/step groups for WebPRMBench and 776 for WebRewardBench. Equal-length truncation uses the shorter candidate's whitespace-token count within each pair. Classifier ties are not counted as correct.

The trajectory-isolated check in Table \ref{tab-T1}(b) retains the same 3,104 pairs and keeps all steps of each episode in one fold. Across source strata, full-rationale accuracy ranges from 92.22\% to 100.00\% on WebPRMBench and from 99.82\% to 100.00\% on WebRewardBench. These strata share underlying data and are not independent replications. Full prefix-length sweeps are retained in the reproducibility records; the manuscript reports the five-word and full-text comparisons.

\subsection{Released-Model Controls and Text Quality}
\label{app-3}

For each model, we use the same pairs across all conditions in Table \ref{tab-T2}. The candidate-only conditions omit the task, page, URL, and history. In these conditions, Web-Shepherd uses a task-independent checklist and samples five feedback responses per candidate.

\emph{WebArbiter's 50\% scores.} We sampled 60 pairs from WebPRMBench, 10 from each of six sources (the three Mind2Web test splits, AssistantBench, WebArena, and WorkArena). In each group, the preferred action appeared first in five pairs and second in five. With actions and rationales hidden (All masked), inputs were identical within each group. Each model's greedy choice was constant within each group, yielding 5/10 per group and 30/60 overall. Under~Action, WebArbiter-3B also scored 30/60, choosing the second candidate 58 times (29 correct) and the first twice (one correct).

The rewriting controls in Figure \ref{fig-3} reuse the Native and PreAct results for the two 8B checkpoints in Table \ref{tab-T2}. Table \ref{tab-A4} adds a second Web-Shepherd sampling seed. These seeds change evaluation sampling, not model training.

\begin{table}[htbp]
\centering
\caption{Released-model controls (accuracy, \%; differences, pp). Length: \ensuremath{\pm}5-word PreAct; Para.: Native paraphrase; Llama: Llama-PreAct; \ensuremath{\Delta}length: Native \ensuremath{-} Length.}
\label{tab-A4}
\begingroup
\setlength{\tabcolsep}{2.3pt}
\renewcommand{\arraystretch}{1.16}
\begin{tabular*}{\linewidth}{@{\extracolsep{\fill}}llrrrrrr@{}}
\toprule
\tabheader{8B model} & \tabheader{Seed} & \tabheader{Native} & \tabheader{PreAct} & \tabheader{Length} & \tabheader{Para.} & \tabheader{Llama} & \tabheader{\ensuremath{\Delta}length [95\% CI]} \\
\midrule
WebArbiter & 20260901 & 98.33 & 75.00 & 73.33 & 90.00 & 71.67 & +25.00 [13.33, 37.29] \\
\addlinespace[3pt]
Web-Shepherd & 20260901 & 93.33 & 70.00 & 80.00 & 93.33 & 75.00 & +13.33 [1.69, 25.00] \\
 & 20260917 & 91.67 & 58.33 & 65.00 & 91.67 & 76.67 & +26.67 [15.79, 38.60] \\
\bottomrule
\end{tabular*}
\endgroup
\end{table}

For the length control, an editor receives the existing PreAct text, its action, and a target word count, but not the Native text, preference label, or later outcome. All 240 edited rationales are within five whitespace-separated words of their Native counterparts; the mean absolute difference is 2.15 words. Texts and membership were frozen before scoring, without using PRM predictions to select edits or examples. AI-assisted review addressed flagged passages and material binding or factual errors. It did not independently verify every inherited statement in the initial PreAct text.

The paraphrase condition instructs the generator to preserve the original rationale's content while changing its expression. The second-generator condition uses Llama-3.1-8B to generate pre-action explanations under the same information restrictions. These procedures test whether the decrease persists across rewriting choices; they do not establish exact semantic equivalence between all text versions. In the first sampling seed, length matching raises Web-Shepherd's score by 10.00 points relative to unmodified PreAct, but leaves a 13.33-point gap to Native. In its second seed, Llama-PreAct scores 18.33 points above unmodified PreAct. Length and generator choice therefore affect the size of the decrease rather than being fully ruled out.

\begin{table}[htbp]
\centering
\caption{Expanded-panel and exact-text non-overlap checks (\%, pp), with 95\% cluster CIs.}
\label{tab-A5}
\begingroup
\setlength{\tabcolsep}{2.2pt}
\renewcommand{\arraystretch}{1.16}
\begin{tabular*}{\linewidth}{@{\extracolsep{\fill}}llrrrrc@{}}
\toprule
\tabheader{8B model} & \tabheader{Subset} & \shortstack{\textbf{Pairs /}\\\textbf{clusters}} & \tabheader{Native} & \tabheader{PreAct} & \tabheader{Decrease [95\% CI]} & \shortstack{\textbf{Correct$\to$wrong /}\\\textbf{wrong$\to$correct}} \\
\midrule
WebArbiter & Full & 204 / 183 & 92.65 & 71.08 & 21.57 [15.12, 28.28] & 50 / 6 \\
 & Non-overlap & 102 / 89 & 85.29 & 70.59 & 14.71 [4.85, 24.75] & 21 / 6 \\
\addlinespace[3pt]
Web-Shepherd & Full & 200 / 126 & 92.50 & 66.00 & 26.50 [19.80, 33.33] & 57 / 4 \\
\bottomrule
\end{tabular*}
\endgroup
\end{table}

The expanded panels use separate frozen text versions and overlap with the smaller panels, so their sample counts are not added. Nine of ten family-by-source strata show a decrease. The exact-text non-overlap check rules out confinement to exactly reused text, but not broader task or semantic overlap.

\subsection{Controlled Training and Per-Seed Source Preferences}
\label{app-4}

All source-assignment groups use 512 training states, expanded to 1,024 rows by reversing candidate order. For each action, \nolinkurl{qwen3-vl-32b-instruct} generates a PreAct alternative to the Native rationale. Aligned, reversed, and shuffled groups change which of these versions is selected, not the state, action, or label. The shuffled allocation is fixed by a state hash before training and is shared across training seeds. Two training seeds therefore do not constitute two independent randomizations of the source allocation. The 512 evaluation states from 80 tasks are held out from the training states.

\begin{table}[htbp]
\centering
\caption{Training settings.}
\label{tab-A6}
\begingroup
\setlength{\tabcolsep}{3pt}
\renewcommand{\arraystretch}{1.16}
\begin{tabular}{@{}L{0.32000\dimexpr\linewidth-4\tabcolsep\relax}C{0.36000\dimexpr\linewidth-4\tabcolsep\relax}C{0.32000\dimexpr\linewidth-4\tabcolsep\relax}@{}}
\toprule
\tabheader{Setting} & \tabheader{Source assignment} & \tabheader{Reconstruction} \\
\midrule
Backbones & Qwen; Llama & Same \\
Training states / order-expanded rows & 512 / 1,024 & 1,024 / 2,048 \\
Updates & 96 & 192 \\
Training seeds & 20260901, 20260917 & Same \\
Target & Preferred-action verdict & Same \\
LoRA rank / alpha / dropout & 64 / 128 / 0.05 & Same \\
LoRA targets & All supported linear targets & Same \\
Learning rate / schedule & $10^{-4}$ / cosine & Same \\
Warm-up ratio & 0.10 & Same \\
Microbatch / accumulation & 1 / 32 & Same \\
Maximum input length & 8,192 tokens & Same \\
Precision / attention & BF16 / SDPA & Same \\
Gradient checkpointing / packing & Enabled / disabled & Same \\
Loss on input prompt & Disabled & Same \\
Ablation settings & --- & 1,024 states, 192 updates, two seeds \\
Repeated main settings & --- & 1,024 / 192 (five seeds) or 2,048 / 384 (three seeds) \\
\bottomrule
\end{tabular}
\endgroup
\end{table}

The source-assignment and reconstruction experiments use the optimization settings in Table \ref{tab-A6} and backbone-specific chat templates, including the configured Qwen3 thinking mode. Targets supervise only the final preference verdict. Groups match updates and example identities, but rationale lengths differ, so input-token totals and FLOPs are not exactly matched. We evaluate fixed final checkpoints, not the best test checkpoint. Per-seed results in Table \ref{tab-A7} use Table \ref{tab-T3}'s strict two-order rule.

\begin{table}[htbp]
\centering
\caption{Per-seed source-probe accuracy (\%) and source gap (pp).}
\label{tab-A7}
\begingroup
\setlength{\tabcolsep}{3pt}
\renewcommand{\arraystretch}{1.16}
\begin{tabular}{@{}L{0.13000\dimexpr\linewidth-10\tabcolsep\relax}C{0.19000\dimexpr\linewidth-10\tabcolsep\relax}C{0.20000\dimexpr\linewidth-10\tabcolsep\relax}C{0.16000\dimexpr\linewidth-10\tabcolsep\relax}C{0.16000\dimexpr\linewidth-10\tabcolsep\relax}C{0.16000\dimexpr\linewidth-10\tabcolsep\relax}@{}}
\toprule
\tabheader{Backbone} & \tabheader{Assignment} & \tabheader{Seed} & \tabheader{Aligned} & \tabheader{Reversed} & \tabheader{Gap (pp)} \\
\midrule
Qwen & Aligned & 20260901 & 99.41 & 5.27 & +94.14 \\
 &  & 20260917 & 99.41 & 7.42 & +91.99 \\
\addlinespace[1.5pt]
 & Reversed & 20260901 & 6.64 & 98.83 & \ensuremath{-}92.19 \\
 &  & 20260917 & 11.13 & 97.85 & \ensuremath{-}86.72 \\
\rowcolor{rowshade}
 & Shuffled & 20260901 & 80.08 & 80.08 & 0.00 \\
\rowcolor{rowshade}
 &  & 20260917 & 82.03 & 79.30 & +2.73 \\
\midrule
Llama & Aligned & 20260901 & 98.83 & 4.49 & +94.34 \\
 &  & 20260917 & 99.41 & 6.64 & +92.77 \\
\addlinespace[1.5pt]
 & Reversed & 20260901 & 4.88 & 98.63 & \ensuremath{-}93.75 \\
 &  & 20260917 & 3.91 & 99.41 & \ensuremath{-}95.51 \\
\rowcolor{rowshade}
 & Shuffled & 20260901 & 88.09 & 84.38 & +3.71 \\
\rowcolor{rowshade}
 &  & 20260917 & 84.77 & 86.33 & \ensuremath{-}1.56 \\
\bottomrule
\end{tabular}
\endgroup
\end{table}

The reported Qwen source probe uses 12,288 stable-backend predictions with no invalid or truncated outputs. Checks cover singleton and batched requests, reordered batches, and a cold restart. Earlier-backend predictions are not mixed into the reported results.

\subsection{WebContrast: Construction, Coverage, and Sensitivity}
\label{app-5}

WebContrast contains 500 distinct source-task IDs and pages from 130 websites, derived from Mind2Web (\citealp{deng2023mind2web}). It combines a repaired 300-page core from 119 websites and 200 harder pages from 95 websites; the website sets overlap. Each page supplies two candidate actions and two valid goals requiring different actions from that fixed pair, giving 1,000 actions and 1,000 goals. Page IDs, source HTML hashes, and normalized observations are checked for duplicates. The label check asks whether the visible page and goal identify the intended action, not whether a future page transition is guaranteed to succeed.

The construction records goals, action targets, checked page facts, and two rationale versions for each action. Core versions originate from two generators. Hard-set versions are fact-checked rewordings, not independent generations from two models. Rationales use page facts and the action description without the test goals, preference labels, competing action, later outcomes, or model scores. Withholding goals keeps the rationale text fixed across goal changes; it is not a guarantee that all information predictive of the answer is absent. Automated checks and AI-assisted review compare targets, action semantics, entities, numerical constraints, and goal-dependent labels against saved HTML. The review records preserve repairs and exclusions. This is not an independent human annotation study or a set of live browser executions.

All updated WebContrast experiments use this frozen 500-page release, including the repaired core texts; old predictions on earlier 300-page versions are not combined with the new results. The benchmark has been inspected and used during development. It is not an untouched confirmation set, and the hard expansion was developed partly in response to performance on earlier items. We report the full set and the two construction strata rather than selecting a favorable subset.

Core300 covers 119 websites and Hard200 covers 95. Together they cover 130 distinct websites in five domains and 30 subdomains. Of the 1,000 goals, 672 ask the agent to select an entity and 136 to set a form value. Among the 298 pages retained from the original benchmark, seven have revised goals, two revised actions and six revised rationale texts, with some overlap. The descriptive annotations were checked against the records with automated and AI-assisted checks.

\emph{Rationale effects and assignment contrasts.} The effects in Figure \ref{fig-5}(a) and Table \ref{tab-A17} are computed within each model before comparing training groups. The primary measure requires both goals correct. Table \ref{tab-A18} also averages correctness over individual goals, so the result does not depend only on requiring two correct choices on a page. Page- and website-cluster estimates and readout comparisons appear in Tables \ref{tab-A_readout_effects} and \ref{tab-A_effect_contrasts}. These interventions test source--label allocation as a whole; they do not identify learned source preference as the sole mediator.

\begin{table}[!htb]
\centering
\caption{Controlled-training rationale effects on all 500 pages. Accuracy in \%, effect in pp; two-seed means and 95\% page-cluster intervals.}
\label{tab-A17}
\begingroup
\setlength{\tabcolsep}{3pt}
\renewcommand{\arraystretch}{1.05}
\begin{tabular}{@{}L{0.12000\dimexpr\linewidth-10\tabcolsep\relax}C{0.17000\dimexpr\linewidth-10\tabcolsep\relax}C{0.14000\dimexpr\linewidth-10\tabcolsep\relax}C{0.14000\dimexpr\linewidth-10\tabcolsep\relax}C{0.18000\dimexpr\linewidth-10\tabcolsep\relax}C{0.25000\dimexpr\linewidth-10\tabcolsep\relax}@{}}
\toprule

\tabheader{Model} & \tabheader{Assignment} & \tabheader{Without} & \tabheader{With} & \tabheader{Effect} & \tabheader{95\% CI} \\
\midrule
Qwen & Aligned & 49.40 & 38.40 & \ensuremath{-}11.00 & [\ensuremath{-}13.85, \ensuremath{-}8.20] \\
 & Reversed & 55.00 & 51.70 & \ensuremath{-}3.30 & [\ensuremath{-}5.55, \ensuremath{-}1.10] \\
 & Shuffled & 57.00 & 61.20 & +4.20 & [2.50, 6.05] \\
\midrule
Llama & Aligned & 30.60 & 12.85 & \ensuremath{-}17.75 & [\ensuremath{-}21.00, \ensuremath{-}14.65] \\
 & Reversed & 30.30 & 18.75 & \ensuremath{-}11.55 & [\ensuremath{-}14.45, \ensuremath{-}8.70] \\
 & Shuffled & 37.70 & 39.00 & +1.30 & [\ensuremath{-}1.15, 3.75] \\
\bottomrule
\end{tabular}
\endgroup

\end{table}

\begin{table}[!htb]
\centering
\caption{Shuffled minus fixed assignment in rationale effect (pp). Paired 95\% page-cluster intervals. Individual-goal scoring averages correctness rather than requiring both goals correct.}
\label{tab-A18}
\begingroup
\setlength{\tabcolsep}{3pt}
\renewcommand{\arraystretch}{1.05}
\begin{tabular}{@{}L{0.11000\dimexpr\linewidth-6\tabcolsep\relax}C{0.23000\dimexpr\linewidth-6\tabcolsep\relax}C{0.33000\dimexpr\linewidth-6\tabcolsep\relax}C{0.33000\dimexpr\linewidth-6\tabcolsep\relax}@{}}
\toprule

\tabheader{Model} & \tabheader{Comparison} & \tabheader{Two-goal effect} & \tabheader{Individual-goal effect} \\
\midrule
Qwen & Shuf.$-$Aligned & +15.20 [12.20, 18.30] & +7.12 [5.50, 8.78] \\
 & Shuf.$-$Reversed & +7.50 [5.30, 9.70] & +3.48 [2.25, 4.73] \\
\addlinespace[3pt]
Llama & Shuf.$-$Aligned & +19.05 [15.35, 22.75] & +9.53 [7.65, 11.45] \\
 & Shuf.$-$Reversed & +12.85 [9.20, 16.40] & +5.83 [3.92, 7.70] \\
\bottomrule
\end{tabular}
\endgroup

\end{table}

\begin{table}[!htb]
\centering
\caption{Rationale effects on 500 pages (pp): primary margin with page/site 95\% intervals, and generated-verdict sensitivity with page intervals. Groups belong to separate controlled and reconstruction suites.}
\label{tab-A_readout_effects}
\begingroup
\setlength{\tabcolsep}{3pt}
\renewcommand{\arraystretch}{1.05}
\begin{tabular}{@{}L{0.08000\dimexpr\linewidth-8\tabcolsep\relax}C{0.14000\dimexpr\linewidth-8\tabcolsep\relax}C{0.26000\dimexpr\linewidth-8\tabcolsep\relax}C{0.26000\dimexpr\linewidth-8\tabcolsep\relax}C{0.26000\dimexpr\linewidth-8\tabcolsep\relax}@{}}
\toprule

\tabheader{Model} & \tabheader{Training} & \tabheader{Margin [page CI]} & \tabheader{Margin [site CI]} & \tabheader{Verdict [page CI]} \\
\midrule
Qwen & Aligned & \ensuremath{-}11.00\newline [\ensuremath{-}13.85, \ensuremath{-}8.20] & \ensuremath{-}11.00\newline [\ensuremath{-}13.90, \ensuremath{-}8.12] & \ensuremath{-}11.45\newline [\ensuremath{-}14.00, \ensuremath{-}8.98] \\
 & Reversed & \ensuremath{-}3.30\newline [\ensuremath{-}5.55, \ensuremath{-}1.10] & \ensuremath{-}3.30\newline [\ensuremath{-}5.43, \ensuremath{-}1.23] & \ensuremath{-}4.30\newline [\ensuremath{-}6.23, \ensuremath{-}2.35] \\
 & Shuffled & +4.20\newline [2.50, 6.05] & +4.20\newline [2.39, 6.15] & +3.15\newline [1.63, 4.72] \\
\cmidrule(l){2-5}
 & Native & \ensuremath{-}1.85\newline [\ensuremath{-}3.95, 0.20] & \ensuremath{-}1.85\newline [\ensuremath{-}4.02, 0.37] & \ensuremath{-}1.52\newline [\ensuremath{-}3.30, 0.25] \\
 & PreAct & +3.75\newline [1.70, 5.85] & +3.75\newline [1.81, 5.70] & +4.65\newline [3.03, 6.35] \\
\midrule
Llama & Aligned & \ensuremath{-}17.75\newline [\ensuremath{-}21.00, \ensuremath{-}14.65] & \ensuremath{-}17.75\newline [\ensuremath{-}21.38, \ensuremath{-}14.17] & +0.40\newline [\ensuremath{-}0.95, 1.75] \\
 & Reversed & \ensuremath{-}11.55\newline [\ensuremath{-}14.45, \ensuremath{-}8.70] & \ensuremath{-}11.55\newline [\ensuremath{-}14.75, \ensuremath{-}8.45] & \ensuremath{-}3.80\newline [\ensuremath{-}5.68, \ensuremath{-}1.95] \\
\bottomrule
\end{tabular}
\endgroup

\end{table}

\begin{table}[!htb]
\centering
\caption{Paired differences in rationale effect (pp). S: Shuffled; P/N: PreAct/Native. Margin is primary; verdict is sensitivity. All 95\% intervals use matched resamples.}
\label{tab-A_effect_contrasts}
\begingroup
\setlength{\tabcolsep}{3pt}
\renewcommand{\arraystretch}{1.05}
\begin{tabular}{@{}L{0.08000\dimexpr\linewidth-8\tabcolsep\relax}C{0.14000\dimexpr\linewidth-8\tabcolsep\relax}C{0.26000\dimexpr\linewidth-8\tabcolsep\relax}C{0.26000\dimexpr\linewidth-8\tabcolsep\relax}C{0.26000\dimexpr\linewidth-8\tabcolsep\relax}@{}}
\toprule

\tabheader{Model} & \tabheader{Contrast} & \tabheader{Margin [page CI]} & \tabheader{Margin [site CI]} & \tabheader{Verdict [page CI]} \\
\midrule
Qwen & S$-$Aligned & +15.20\newline [12.20, 18.30] & +15.20\newline [12.09, 18.31] & +14.60\newline [11.80, 17.40] \\
 & S$-$Reversed & +7.50\newline [5.30, 9.70] & +7.50\newline [5.28, 9.78] & +7.45\newline [5.30, 9.60] \\
 & P$-$N & +5.60\newline [3.35, 7.95] & +5.60\newline [3.25, 7.92] & +6.17\newline [4.23, 8.18] \\
\addlinespace[3pt]
Llama & S$-$Aligned & +19.05\newline [15.35, 22.75] & +19.05\newline [15.19, 22.96] & +0.45\newline [\ensuremath{-}1.75, 2.62] \\
 & S$-$Reversed & +12.85\newline [9.20, 16.40] & +12.85\newline [9.10, 16.65] & +4.65\newline [2.35, 6.98] \\
 & P$-$N & +18.75\newline [15.05, 22.50] & +18.75\newline [15.49, 22.02] & +8.97\newline [6.45, 11.45] \\
\bottomrule
\end{tabular}
\endgroup

\end{table}

An input audit verifies identical pages, goals, actions, and rationale text across the controlled and Native/PreAct diagnostic suites. The suites use different system prompts and inference interfaces, while all groups within each suite share complete evaluation inputs. We therefore estimate effects within each suite rather than treating Figure \ref{fig-5}'s two panels as one fully matched five-group experiment. This rationale-effect analysis was specified after earlier results were available.

The strata in Table \ref{tab-A_controlled_strata} also expose difficulty effects. Some older 8B configurations have very low two-goal accuracy on the hard set. A small harm rate there is not itself evidence of robustness, because harm cannot exceed accuracy without rationales. The no-rationale and individual-goal scores should be read alongside the effect.

\begin{table}[!htb]
\centering
\caption{Fixed Core300/Hard200 strata: no-rationale and rationale two-goal accuracies, rationale effect with page 95\% CI, and mean individual-goal accuracy with rationales. Accuracy in \%, effect in pp.}
\label{tab-A_controlled_strata}
\begingroup
\setlength{\tabcolsep}{3pt}
\renewcommand{\arraystretch}{1.05}
\begin{tabular}{@{}L{0.09000\dimexpr\linewidth-12\tabcolsep\relax}C{0.13000\dimexpr\linewidth-12\tabcolsep\relax}C{0.13000\dimexpr\linewidth-12\tabcolsep\relax}C{0.10000\dimexpr\linewidth-12\tabcolsep\relax}C{0.10000\dimexpr\linewidth-12\tabcolsep\relax}C{0.33000\dimexpr\linewidth-12\tabcolsep\relax}C{0.12000\dimexpr\linewidth-12\tabcolsep\relax}@{}}
\toprule

\tabheader{Model} & \tabheader{Training} & \tabheader{Stratum} & \tabheader{None} & \tabheader{With} & \tabheader{Effect [95\% CI]} & \tabheader{Single} \\
\midrule
Qwen & Aligned & Core300 & 78.50 & 59.67 & \ensuremath{-}18.83 [\ensuremath{-}23.00, \ensuremath{-}14.67] & 79.83 \\
 &  & Hard200 & 5.75 & 6.50 & +0.75 [\ensuremath{-}1.63, 3.12] & 52.44 \\
\addlinespace[1.5pt]
 & Reversed & Core300 & 86.50 & 80.67 & \ensuremath{-}5.83 [\ensuremath{-}8.92, \ensuremath{-}2.67] & 90.33 \\
 &  & Hard200 & 7.75 & 8.25 & +0.50 [\ensuremath{-}2.50, 3.50] & 53.19 \\
\addlinespace[1.5pt]
 & Shuffled & Core300 & 89.67 & 94.00 & +4.33 [2.17, 6.58] & 96.96 \\
 &  & Hard200 & 8.00 & 12.00 & +4.00 [1.13, 7.00] & 54.19 \\
\addlinespace[3pt]
Llama & Aligned & Core300 & 49.67 & 20.00 & \ensuremath{-}29.67 [\ensuremath{-}34.42, \ensuremath{-}24.92] & 59.92 \\
 &  & Hard200 & 2.00 & 2.12 & +0.13 [\ensuremath{-}1.50, 1.75] & 50.31 \\
\addlinespace[1.5pt]
 & Reversed & Core300 & 49.83 & 30.58 & \ensuremath{-}19.25 [\ensuremath{-}23.83, \ensuremath{-}14.75] & 65.29 \\
 &  & Hard200 & 1.00 & 1.00 & +0.00 [\ensuremath{-}1.38, 1.12] & 49.38 \\
\addlinespace[1.5pt]
 & Shuffled & Core300 & 61.67 & 62.25 & +0.58 [\ensuremath{-}3.17, 4.42] & 81.08 \\
 &  & Hard200 & 1.75 & 4.12 & +2.38 [0.25, 4.62] & 51.00 \\
\bottomrule
\end{tabular}
\endgroup

\end{table}

\begin{table}[!htb]
\centering
\caption{Shuffled minus Aligned no-rationale accuracy and conditional-flip reduction (pp). Intervals are paired 95\% intervals with the stated clustering.}
\label{tab-A8}
\begingroup
\setlength{\tabcolsep}{3pt}
\renewcommand{\arraystretch}{1.05}
\begin{tabular}{@{}L{0.11000\dimexpr\linewidth-6\tabcolsep\relax}C{0.29000\dimexpr\linewidth-6\tabcolsep\relax}C{0.29000\dimexpr\linewidth-6\tabcolsep\relax}C{0.31000\dimexpr\linewidth-6\tabcolsep\relax}@{}}
\toprule

\tabheader{Model} & \tabheader{Goal gain [page CI]} & \tabheader{Goal gain [site CI]} & \tabheader{Flip reduction [page CI]} \\
\midrule
Qwen & +7.60 [5.50, 9.80] & +7.60 [5.60, 9.68] & +24.52 [21.24, 27.84] \\
Llama & +7.10 [4.30, 10.10] & +7.10 [4.04, 10.27] & +30.66 [27.11, 34.33] \\
\bottomrule
\end{tabular}
\endgroup

\end{table}

\emph{Readout sensitivity.} Margin scoring combines preference log probabilities across candidate orders before choosing an action. Generated-verdict scoring instead checks both goals separately within each displayed order, then averages orders. These are different measurements. Under margin scoring, Aligned Llama has a -17.75-point rationale effect, whereas its generated-verdict effect is +0.40; Shuffled minus Aligned is only +0.45 under generated verdicts, with a page interval spanning zero. Thus the strong Llama harm result is specific to the primary readout. Qwen's assignment effects and both reconstruction effects are less sensitive to this choice. Per-seed values and choice resolution are retained in Tables \ref{tab-A9} and \ref{tab-A9b}.

\begin{table}[!htb]
\centering
\caption{Readout sensitivity on all 500 pages, by training seed. M: order-symmetric margin; V: generated-verdict scoring averaged over orders. Accuracy in \%, rationale effect in pp.}
\label{tab-A9}
\begingroup
\setlength{\tabcolsep}{3pt}
\renewcommand{\arraystretch}{1.05}
\begin{tabular}{@{}L{0.10500\dimexpr\linewidth-12\tabcolsep\relax}C{0.15000\dimexpr\linewidth-12\tabcolsep\relax}C{0.18000\dimexpr\linewidth-12\tabcolsep\relax}C{0.13000\dimexpr\linewidth-12\tabcolsep\relax}C{0.13000\dimexpr\linewidth-12\tabcolsep\relax}C{0.15250\dimexpr\linewidth-12\tabcolsep\relax}C{0.15250\dimexpr\linewidth-12\tabcolsep\relax}@{}}
\toprule

\tabheader{Model} & \tabheader{Assign.} & \tabheader{Seed} & \tabheader{M acc.} & \tabheader{V acc.} & \tabheader{M effect} & \tabheader{V effect} \\
\midrule
Qwen & Aligned & 20260901 & 45.80 & 39.00 & \ensuremath{-}16.00 & \ensuremath{-}12.95 \\
 &  & 20260917 & 53.00 & 50.00 & \ensuremath{-}6.00 & \ensuremath{-}9.95 \\
\addlinespace[1.5pt]
 & Reversed & 20260901 & 54.40 & 42.90 & \ensuremath{-}9.30 & \ensuremath{-}13.15 \\
 &  & 20260917 & 55.60 & 52.00 & +2.70 & +4.55 \\
\addlinespace[1.5pt]
 & Shuffled & 20260901 & 57.60 & 55.70 & +3.30 & +3.35 \\
 &  & 20260917 & 56.40 & 55.70 & +5.10 & +2.95 \\
\addlinespace[3pt]
Llama & Aligned & 20260901 & 30.80 & 0.50 & \ensuremath{-}16.10 & +6.65 \\
 &  & 20260917 & 30.40 & 17.90 & \ensuremath{-}19.40 & \ensuremath{-}5.85 \\
\addlinespace[1.5pt]
 & Reversed & 20260901 & 33.80 & 14.70 & \ensuremath{-}10.70 & +6.15 \\
 &  & 20260917 & 26.80 & 27.70 & \ensuremath{-}12.40 & \ensuremath{-}13.75 \\
\addlinespace[1.5pt]
 & Shuffled & 20260901 & 36.20 & 26.90 & +0.40 & +2.00 \\
 &  & 20260917 & 39.20 & 37.30 & +2.20 & \ensuremath{-}0.30 \\
\bottomrule
\end{tabular}
\endgroup

\end{table}

\begin{table}[!htb]
\centering
\caption{Confirmed flips/resolved comparisons, with 1000 planned comparisons per seed. Flip averages the seed-specific conditional rates. Bounds (\%) treat unresolved comparisons as non-flips or flips.}
\label{tab-A9b}
\begingroup
\setlength{\tabcolsep}{3pt}
\renewcommand{\arraystretch}{1.05}
\begin{tabular}{@{}L{0.10000\dimexpr\linewidth-10\tabcolsep\relax}C{0.16000\dimexpr\linewidth-10\tabcolsep\relax}C{0.19000\dimexpr\linewidth-10\tabcolsep\relax}C{0.19000\dimexpr\linewidth-10\tabcolsep\relax}C{0.18000\dimexpr\linewidth-10\tabcolsep\relax}C{0.18000\dimexpr\linewidth-10\tabcolsep\relax}@{}}
\toprule

\tabheader{Model} & \tabheader{Assignment} & \tabheader{20260901} & \tabheader{20260917} & \tabheader{Flip (\%)} & \tabheader{Flip bounds} \\
\midrule
Qwen & Aligned & 379/985 & 253/990 & 32.02 & [31.60, 32.85] \\
 & Reversed & 317/982 & 164/990 & 24.42 & [24.05, 25.45] \\
 & Shuffled & 64/990 & 84/986 & 7.49 & [7.40, 8.60] \\
\addlinespace[3pt]
Llama & Aligned & 425/979 & 544/967 & 49.83 & [48.45, 51.15] \\
 & Reversed & 449/973 & 518/980 & 49.50 & [48.35, 50.70] \\
 & Shuffled & 228/986 & 149/979 & 19.17 & [18.85, 20.60] \\
\bottomrule
\end{tabular}
\endgroup

\end{table}

Unknown or invalid choices remain incorrect. A valid generated verdict can still yield an unresolved symmetric margin, so generation validity and margin resolution are tracked separately. Step zero in the learning curves has no canonical margin coverage and is not interpreted as zero ability. A further post-hoc tie check assigns expected correctness 0.5 to each valid symmetric goal tie, multiplying the two goal credits within a page; invalid and unavailable margins remain incorrect. This sensitivity assumes independent fair resolution of goal ties and does not replace the primary threshold. Its estimates and conservative tie envelopes are retained in the machine-readable results.

For each seed's 1,000 planned rationale-version comparisons, Table \ref{tab-A9b} retains confirmed flips, resolved comparisons, conditional rates, and full-denominator bounds. Bootstrap resamples recompute the conditional denominator. This presentation was chosen after inspecting earlier results; unresolved comparisons are not silently counted as stable choices.

\subsection{Learning Curves and Mid-Training Intervention}
\label{app-6}

\begin{figure}[htbp]
\centering
\includegraphics[width=\linewidth]{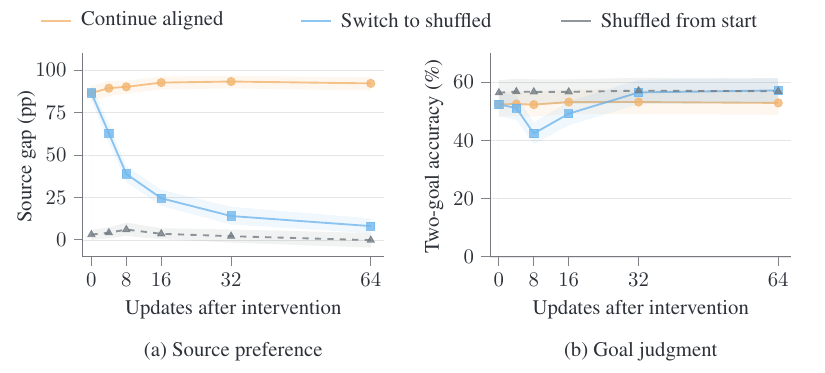}
\caption{Mid-training intervention. (a) Source gap on 128 states. (b) No-rationale two-goal accuracy on 500 pages. Bands show pointwise 95\% task- and page-cluster intervals, respectively.}
\label{fig-4}
\end{figure}

We fork an Aligned Qwen model after 32 updates. One copy retains Aligned assignments and another switches to Shuffled for 64 further updates; from-start Shuffled is a fixed-budget reference, not a branch of that checkpoint. The two panels in Figure \ref{fig-4} use different evaluation sets: the unchanged source-gap probe has 128 states from 80 tasks, whereas goal judgment uses all 500 WebContrast pages without current rationales. At update 96, switching reduces the source gap from 92.19 to 8.12 points and improves no-rationale two-goal accuracy by 4.30 points over continued Aligned training.

\begin{figure}[htbp]
\centering
\includegraphics[width=\linewidth]{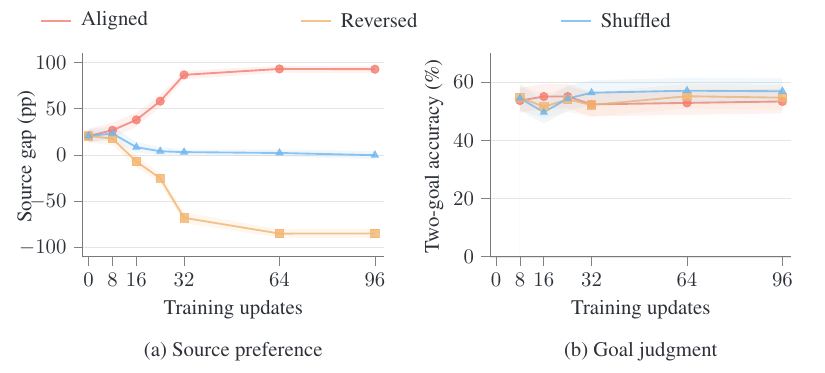}
\caption{Formation curves. (a) Source gap on the unchanged 128-state probe (pp). (b) No-rationale two-goal accuracy on WebContrast (\%). Bands show pointwise 95\% cluster intervals.}
\label{fig-A1}
\end{figure}

These curve runs are separate from the final models in Table \ref{tab-T3}. The formation curves in Figure \ref{fig-A1} average two Qwen seeds for Aligned, Reversed, and from-start Shuffled. Step-zero goal accuracy is unavailable under the primary margin readout, rather than a measurement of zero ability. At step 8, source gaps are 26.72, 17.66, and 23.12 points; by step 32 they are 86.56, -67.81, and 3.12.

\begin{figure}[htbp]
\centering
\includegraphics[width=\linewidth]{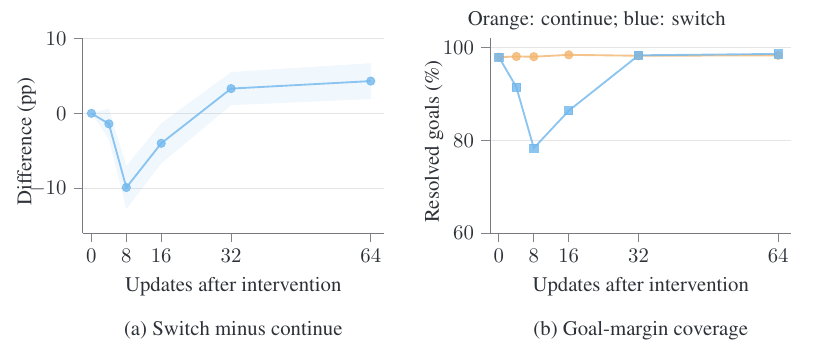}
\caption{Intervention sensitivity. (a) Switch-minus-continue goal accuracy (pp), with the simultaneous 95\% page-cluster band. (b) Definite goal-choice coverage (\%).}
\label{fig-A2}
\end{figure}

The paired switch-minus-continue comparison in Figure \ref{fig-A2} and Table \ref{tab-A11} retains all five post-intervention checkpoints. Its simultaneous 95\% band covers those five differences; the shared-start difference is exactly zero. The final +4.30-point difference has a simultaneous page-cluster interval of [1.90, 6.70]. Early decreases coincide with lower margin-choice coverage, as shown in the second panel, and are not discarded. The curve supports delayed recovery of goal judgment without current rationales; it does not directly measure recovery of rationale benefit.

\begin{table}[!htb]
\centering
\caption{Switch minus continue in no-rationale two-goal accuracy on 500 pages. The 95\% band simultaneously covers the five intervention checkpoints.}
\label{tab-A11}
\begingroup
\setlength{\tabcolsep}{3pt}
\renewcommand{\arraystretch}{1.05}
\begin{tabular}{@{}L{0.28000\dimexpr\linewidth-4\tabcolsep\relax}C{0.28000\dimexpr\linewidth-4\tabcolsep\relax}C{0.44000\dimexpr\linewidth-4\tabcolsep\relax}@{}}
\toprule

\tabheader{Updates after switch} & \tabheader{Difference (pp)} & \tabheader{Simultaneous 95\% band} \\
\midrule
4 & \ensuremath{-}1.40 & [\ensuremath{-}3.45, 0.65] \\
8 & \ensuremath{-}9.90 & [\ensuremath{-}12.80, \ensuremath{-}7.00] \\
16 & \ensuremath{-}4.00 & [\ensuremath{-}6.69, \ensuremath{-}1.31] \\
32 & +3.30 & [1.09, 5.51] \\
64 & +4.30 & [1.90, 6.70] \\
\bottomrule
\end{tabular}
\endgroup

\end{table}

\subsection{PreAct Reconstruction and Transfer Results}
\label{app-7}

In the original 1,024-state comparison, PreAct replaces only the current candidate rationale spans. Its compatibility audit verifies all 1,024 states and 2,048 order-expanded rows against the original-data version: sample order, actions, labels, historical context, candidate-order permutations, prompt text outside those spans, and verdict targets are unchanged. Generation and review inputs omit historical thoughts, while the original history supplied to the trained PRM remains intact.

The generator receives the task, current page, URLs, prior actions, and the action to explain. It does not receive preference labels, sibling candidates, original rationales, later observations, branch rewards, or benchmark predictions. Both sides use a common 60--90-word budget. The logged API model identifiers are ``qwen3.8-max-0902'' for generation and ``qwen3.7-max-2026-06-08'' for factual review. Both calls use temperature 0 and a 1,024-token thinking budget, with output caps of 2,400 and 2,200 tokens. The generator also supplies supporting source quotations in a separate review record; those quotations are not inserted into the PRM training input.

Factual review checks action-target binding, task constraints, current-state claims, action semantics, unsupported assertions, and outcome claims. An additional assistant inspection covered 32 candidate rationales from 16 states. It initially marked six passages as requiring substantive repair and two as optional refinements; eight paragraphs were revised, and all 32 final text hashes were checked. This is a targeted AI-assisted audit, not a randomized error-rate estimate or independent human consensus. The Native--PreAct comparison tests the reconstruction procedure as a whole. Appendix \ref{app-extended} examines information access, teacher and prompt, and factual review in matched contrasts.

\begin{table}[!htb]
\centering
\caption{Effect of the same rationales on WebContrast (500 pages). Two-seed means; effect is with minus without (pp). CI: 95\% page-cluster interval.}
\label{tab-T7}
\begingroup
\setlength{\tabcolsep}{3pt}
\renewcommand{\arraystretch}{1.05}
\begin{tabular}{@{}L{0.12000\dimexpr\linewidth-10\tabcolsep\relax}C{0.14000\dimexpr\linewidth-10\tabcolsep\relax}C{0.14000\dimexpr\linewidth-10\tabcolsep\relax}C{0.14000\dimexpr\linewidth-10\tabcolsep\relax}C{0.17000\dimexpr\linewidth-10\tabcolsep\relax}C{0.29000\dimexpr\linewidth-10\tabcolsep\relax}@{}}
\toprule

\tabheader{Model} & \tabheader{Training} & \tabheader{Without\newline rat. (\%)} & \tabheader{With\newline rat. (\%)} & \tabheader{Effect (pp)} & \tabheader{95\% CI} \\
\midrule
Qwen & Native & 56.60 & 54.75 & \ensuremath{-}1.85 & [\ensuremath{-}3.95, 0.20] \\
\rowcolor{rowshade}
 & PreAct & 56.40 & 60.15 & +3.75 & [1.70, 5.85] \\
\midrule
Llama & Native & 38.80 & 24.65 & \ensuremath{-}14.15 & [\ensuremath{-}17.25, \ensuremath{-}11.15] \\
\rowcolor{rowshade}
 & PreAct & 46.40 & 51.00 & +4.60 & [2.30, 6.90] \\
\bottomrule
\end{tabular}
\endgroup

\end{table}

The same fixed test rationales lower Native accuracy and raise PreAct accuracy in the two-seed means. For Qwen, the no-rationale accuracies are 56.60\% and 56.40\%, so this contrast is not simply a uniform increase in baseline accuracy. Native Qwen's own -1.85-point effect has a page interval of [-3.95, 0.20]; the paired improvement to PreAct is +5.60 [3.35, 7.95]. Llama's paired improvement is +18.75 [15.05, 22.50]. Table \ref{tab-A_effect_contrasts} also gives website clustering and generated-verdict sensitivity.

\begin{table}[!htb]
\centering
\caption{Per-seed rationale effects on all 500 pages (pp). Interaction: PreAct effect minus Native effect, with paired page 95\% CI.}
\label{tab-A16}
\begingroup
\setlength{\tabcolsep}{3pt}
\renewcommand{\arraystretch}{1.05}
\begin{tabular}{@{}L{0.10000\dimexpr\linewidth-8\tabcolsep\relax}C{0.18000\dimexpr\linewidth-8\tabcolsep\relax}C{0.15000\dimexpr\linewidth-8\tabcolsep\relax}C{0.15000\dimexpr\linewidth-8\tabcolsep\relax}C{0.42000\dimexpr\linewidth-8\tabcolsep\relax}@{}}
\toprule

\tabheader{Model} & \tabheader{Seed} & \tabheader{Native} & \tabheader{PreAct} & \tabheader{Interaction [95\% CI]} \\
\midrule
Qwen & 20260901 & +0.70 & +4.20 & +3.50 [0.70, 6.30] \\
 & 20260917 & \ensuremath{-}4.40 & +3.30 & +7.70 [4.80, 10.70] \\
\addlinespace[3pt]
Llama & 20260901 & \ensuremath{-}13.50 & +2.90 & +16.40 [11.90, 21.10] \\
 & 20260917 & \ensuremath{-}14.80 & +6.30 & +21.10 [16.70, 25.50] \\
\bottomrule
\end{tabular}
\endgroup

\end{table}

\begin{figure}[htbp]
\centering
\includegraphics[width=.51\linewidth]{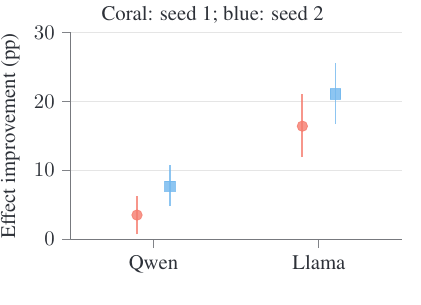}
\caption{Paired PreAct-minus-Native rationale effects on 500 pages (pp), by training seed; bars show 95\% page-cluster intervals.}
\label{fig-6}
\end{figure}

All four per-seed improvements in Table \ref{tab-A16} are positive, as illustrated in Figure \ref{fig-6}. A negative-to-positive effect describes the two-seed mean, not necessarily every run. WebContrast's goal-blind rationales are held fixed between models; they are not naturally sampled actor thoughts. The reconstruction experiment jointly changes information access, generator, and factual review, using otherwise matched training.

\emph{Help and harm.} For each page, rationale version, and seed, help counts a change from incorrect without rationales to correct with them; harm counts the reverse. Correctness here requires both goals correct. We average across versions and seeds before averaging pages, always using the complete page denominator. Unknown choices remain incorrect. Help minus harm recovers the rationale effect.

\begin{table}[!htb]
\centering
\caption{Help and harm as percentages of all 500 pages, averaged over versions and seeds. Net is help minus harm (pp).}
\label{tab-A19}
\begingroup
\setlength{\tabcolsep}{3pt}
\renewcommand{\arraystretch}{1.05}
\begin{tabular}{@{}L{0.13000\dimexpr\linewidth-8\tabcolsep\relax}C{0.18000\dimexpr\linewidth-8\tabcolsep\relax}C{0.22000\dimexpr\linewidth-8\tabcolsep\relax}C{0.22000\dimexpr\linewidth-8\tabcolsep\relax}C{0.25000\dimexpr\linewidth-8\tabcolsep\relax}@{}}
\toprule

\tabheader{Model} & \tabheader{Training} & \tabheader{Help} & \tabheader{Harm} & \tabheader{Net} \\
\midrule
Qwen & Native & 4.40 & 6.25 & \ensuremath{-}1.85 \\
 & PreAct & 6.05 & 2.30 & +3.75 \\
\addlinespace[3pt]
Llama & Native & 5.25 & 19.40 & \ensuremath{-}14.15 \\
 & PreAct & 8.20 & 3.60 & +4.60 \\
\bottomrule
\end{tabular}
\endgroup

\end{table}

Both backbones gain corrective help, but reduced harm contributes more to the net improvement. Qwen's harm rate falls from 6.25\% to 2.30\%, and Llama's from 19.40\% to 3.60\%. Table \ref{tab-A_repair_strata} retains the core and hard strata and individual-goal scoring; difficulty changes the opportunity for an explanation to correct or overturn a choice.

\begin{table}[!htb]
\centering
\caption{Fixed Core300/Hard200 strata: no-rationale and rationale two-goal accuracies, rationale effect with page 95\% CI, and mean individual-goal accuracy with rationales. Accuracy in \%, effect in pp.}
\label{tab-A_repair_strata}
\begingroup
\setlength{\tabcolsep}{3pt}
\renewcommand{\arraystretch}{1.05}
\begin{tabular}{@{}L{0.09000\dimexpr\linewidth-12\tabcolsep\relax}C{0.13000\dimexpr\linewidth-12\tabcolsep\relax}C{0.13000\dimexpr\linewidth-12\tabcolsep\relax}C{0.10000\dimexpr\linewidth-12\tabcolsep\relax}C{0.10000\dimexpr\linewidth-12\tabcolsep\relax}C{0.33000\dimexpr\linewidth-12\tabcolsep\relax}C{0.12000\dimexpr\linewidth-12\tabcolsep\relax}@{}}
\toprule

\tabheader{Model} & \tabheader{Training} & \tabheader{Stratum} & \tabheader{None} & \tabheader{With} & \tabheader{Effect [95\% CI]} & \tabheader{Single} \\
\midrule
Qwen & Native & Core300 & 88.84 & 85.67 & \ensuremath{-}3.17 [\ensuremath{-}5.92, \ensuremath{-}0.42] & 92.79 \\
 &  & Hard200 & 8.25 & 8.38 & +0.13 [\ensuremath{-}3.00, 3.25] & 53.06 \\
\addlinespace[1.5pt]
 & PreAct & Core300 & 89.00 & 94.00 & +5.00 [2.25, 7.92] & 96.96 \\
 &  & Hard200 & 7.50 & 9.38 & +1.88 [\ensuremath{-}1.12, 4.88] & 53.31 \\
\addlinespace[3pt]
Llama & Native & Core300 & 63.67 & 39.25 & \ensuremath{-}24.42 [\ensuremath{-}29.08, \ensuremath{-}19.75] & 69.54 \\
 &  & Hard200 & 1.50 & 2.75 & +1.25 [\ensuremath{-}0.25, 2.75] & 50.31 \\
\addlinespace[1.5pt]
 & PreAct & Core300 & 74.84 & 80.42 & +5.58 [2.08, 9.08] & 90.21 \\
 &  & Hard200 & 3.75 & 6.88 & +3.12 [0.88, 5.50] & 52.62 \\
\bottomrule
\end{tabular}
\endgroup

\end{table}

\begin{table}[!htb]
\centering
\caption{WebContrast flip statistics (\%), two-seed means. Bounds retain all planned comparisons; no-rationale accuracy requires both goals correct.}
\label{tab-A15}
\begingroup
\setlength{\tabcolsep}{3pt}
\renewcommand{\arraystretch}{1.05}
\begin{tabular}{@{}L{0.12000\dimexpr\linewidth-10\tabcolsep\relax}C{0.15000\dimexpr\linewidth-10\tabcolsep\relax}C{0.15000\dimexpr\linewidth-10\tabcolsep\relax}C{0.15000\dimexpr\linewidth-10\tabcolsep\relax}C{0.23000\dimexpr\linewidth-10\tabcolsep\relax}C{0.20000\dimexpr\linewidth-10\tabcolsep\relax}@{}}
\toprule

\tabheader{Model} & \tabheader{Training} & \tabheader{Flip} & \tabheader{Coverage} & \tabheader{Flip bounds} & \tabheader{No-rat. acc.} \\
\midrule
Qwen & Native & 14.81 & 98.70 & [14.60, 15.90] & 56.60 \\
 & PreAct & 5.44 & 99.20 & [5.40, 6.20] & 56.40 \\
\addlinespace[3pt]
Llama & Native & 43.33 & 97.00 & [42.05, 45.05] & 38.80 \\
 & PreAct & 6.03 & 98.75 & [5.95, 7.20] & 46.40 \\
\bottomrule
\end{tabular}
\endgroup

\end{table}

Version flip rates in Table \ref{tab-A15} use resolved comparisons and average the per-seed ratios. The mean resolved coverages for Native/PreAct are 98.70/99.20\% for Qwen and 97.00/98.75\% for Llama. Each seed contributes 1,000 planned comparisons. Full-denominator bounds are retained with the conditional rates; no-rationale accuracy improves for Llama but is nearly unchanged for Qwen.

All Collection views in Table \ref{tab-A12} share one holdout and retain the source dataset's chosen/rejected labels. The WebLINX column combines 204 reference-anchored pairs from the test\_geo and test\_vis splits. Each pairs a demonstrated action with an alternative that targets a different element, and treats the demonstrated action as the reference. These pairs use no candidate rationales: the demonstrations do not provide them, and we do not add them to either candidate. These two evaluations use preference or demonstration labels rather than paired execution rewards.

\begin{table}[htbp]
\centering
\caption{Per-seed Collection and WebLINX accuracy (\%); ``No rat.'' omits current candidate rationales.}
\label{tab-A12}
\begingroup
\setlength{\tabcolsep}{3pt}
\renewcommand{\arraystretch}{1.16}
\begin{tabular}{@{}L{0.12000\dimexpr\linewidth-12\tabcolsep\relax}C{0.13000\dimexpr\linewidth-12\tabcolsep\relax}C{0.17000\dimexpr\linewidth-12\tabcolsep\relax}C{0.14000\dimexpr\linewidth-12\tabcolsep\relax}C{0.14000\dimexpr\linewidth-12\tabcolsep\relax}C{0.14000\dimexpr\linewidth-12\tabcolsep\relax}C{0.16000\dimexpr\linewidth-12\tabcolsep\relax}@{}}
\toprule
 & & & \multicolumn{3}{c}{\textbf{Collection}} & \textbf{WebLINX} \\ \cmidrule(lr){4-6}\cmidrule(l){7-7}
\tabheader{Backbone} & \tabheader{Training} & \tabheader{Seed} & \tabheader{Native} & \tabheader{PreAct} & \tabheader{No rat.} & \tabheader{No rat.} \\
\midrule
Qwen & Native & 20260901 & 98.63 & 75.98 & 77.15 & 80.64 \\
 &  & 20260917 & 99.41 & 70.12 & 74.61 & 77.45 \\
\rowcolor{rowshade}
 & PreAct & 20260901 & 84.18 & 84.18 & 82.03 & 81.86 \\
\rowcolor{rowshade}
 &  & 20260917 & 85.35 & 82.62 & 81.25 & 83.09 \\
\midrule
Llama & Native & 20260901 & 99.61 & 67.77 & 56.25 & 48.04 \\
 &  & 20260917 & 99.02 & 68.16 & 65.23 & 54.41 \\
\rowcolor{rowshade}
 & PreAct & 20260901 & 80.08 & 80.66 & 77.34 & 58.82 \\
\rowcolor{rowshade}
 &  & 20260917 & 77.54 & 81.25 & 77.73 & 58.82 \\
\bottomrule
\end{tabular}
\endgroup
\end{table}

\begin{table}[htbp]
\centering
\caption{PreAct minus Native (pp; paired task-cluster 95\% CIs).}
\label{tab-A13}
\begingroup
\setlength{\tabcolsep}{3pt}
\renewcommand{\arraystretch}{1.16}
\begin{tabular*}{\linewidth}{@{\extracolsep{\fill}}llcc@{}}
\toprule
\tabheader{Dataset} & \tabheader{Input} & \tabheader{Qwen} & \tabheader{Llama} \\
\midrule
Collection & Native rat. & \ensuremath{-}14.26 [\ensuremath{-}18.63, \ensuremath{-}10.21] & \ensuremath{-}20.51 [\ensuremath{-}25.19, \ensuremath{-}16.01] \\
 & PreAct rat. & +10.35 [5.22, 15.58] & +12.99 [7.67, 18.26] \\
 & No rat. & +5.76 [2.23, 9.39] & +16.80 [12.64, 20.95] \\
\addlinespace[3pt]
WebLINX & No rat. & +3.43 [0.61, 6.37] & +7.60 [2.33, 12.75] \\
\addlinespace[3pt]
WebShop (non-ties) & Natural rat. & +1.07 [\ensuremath{-}6.12, 8.64] & +18.05 [7.52, 28.81] \\
 & No rat. & +1.23 [\ensuremath{-}4.71, 7.38] & +11.94 [2.46, 21.50] \\
\bottomrule
\end{tabular*}
\endgroup
\end{table}

The offline WebShop comparisons use AgentRM's public search trees (\citealp{xia2025agentrm}). Candidates share a parent state and have matching logged continuations ending in purchase-score receipts. Of 283 pairs from 78 tasks, 167 have equal rewards. Tables \ref{tab-T6} and \ref{tab-A13} use the remaining 116 pairs from 47 tasks to measure how often the PRM picks the higher-reward branch. This post-hoc filter applies to every model and input condition. We aggregate over candidate orders, receipt pairs, decisions and parent states, giving each task equal weight. PreAct's mean selection accuracy exceeds Native's in both input conditions on both backbones. The paired intervals include zero for Qwen and exclude zero for Llama. Table \ref{tab-A14} includes all 283 pairs and reports conditional branch reward multiplied by 100. In the separate closed-loop evaluation (Table \ref{tab-online}), the environment executes PRM-selected actions on 200 tasks and supplies terminal rewards and task success.

\begin{table}[htbp]
\centering
\caption{Full-set WebShop branch rewards ($\times 100$). \ensuremath{\Delta}: PreAct minus Native; rat.: current candidate rationale.}
\label{tab-A14}
\begingroup
\setlength{\tabcolsep}{3pt}
\renewcommand{\arraystretch}{1.16}
\begin{tabular}{@{}L{0.14000\dimexpr\linewidth-6\tabcolsep\relax}C{0.20000\dimexpr\linewidth-6\tabcolsep\relax}C{0.33000\dimexpr\linewidth-6\tabcolsep\relax}C{0.33000\dimexpr\linewidth-6\tabcolsep\relax}@{}}
\toprule
\tabheader{Backbone} & \tabheader{Training} & \tabheader{Natural rat.} & \tabheader{No rat.} \\
\midrule
Qwen & Native & 53.70 & 53.73 \\
\rowcolor{rowshade}
 & PreAct & 53.77 & 53.77 \\
 & \ensuremath{\Delta} [95\% CI] & +0.08 [\ensuremath{-}0.87, 1.11] & +0.05 [\ensuremath{-}0.65, 0.76] \\
\midrule
Llama & Native & 51.42 & 52.71 \\
\rowcolor{rowshade}
 & PreAct & 53.71 & 53.80 \\
 & \ensuremath{\Delta} [95\% CI] & +2.29 [0.73, 4.04] & +1.09 [\ensuremath{-}0.42, 2.58] \\
\bottomrule
\end{tabular}
\endgroup
\end{table}

\emph{Rationale effects across datasets.} We repeat matched with/without-current-rationale comparisons on Collection and WebShop, using their original state or task weights. Table \ref{tab-A20} reports the within-model effects and their direct difference between training recipes. On WebShop, Llama's average loss from adding natural rationales decreases from 8.62 to 2.51 points for selection accuracy and from 1.29 to 0.09 for logged reward. The paired intervals quantify uncertainty in these changes: all six between-recipe differences in Table \ref{tab-A20} include zero.

\begin{table}[htbp]
\centering
\caption{Rationale effects beyond WebContrast. On Collection, both models are tested with and without PreAct rationales. Collection and WebShop selection effects are accuracy differences (pp); WebShop reward effects use logged conditional reward $\times 100$. Interaction CIs resample tasks.}
\label{tab-A20}
\begingroup
\setlength{\tabcolsep}{3pt}
\renewcommand{\arraystretch}{1.16}
\begin{tabular*}{\linewidth}{@{\extracolsep{\fill}}llccc@{}}
\toprule
\tabheader{Backbone} & \tabheader{Evaluation} & \tabheader{Native effect} & \tabheader{PreAct effect} & \tabheader{Interaction [95\% CI]} \\
\midrule
Qwen & Collection (PreAct rat.) & \ensuremath{-}2.83 & +1.76 & +4.59 [\ensuremath{-}0.68, 9.94] \\
 & WebShop selection & \ensuremath{-}0.70 & \ensuremath{-}0.86 & \ensuremath{-}0.16 [\ensuremath{-}9.47, 9.01] \\
 & WebShop reward & \ensuremath{-}0.03 & \ensuremath{-}0.00 & +0.03 [\ensuremath{-}1.20, 1.27] \\
\midrule
Llama & Collection (PreAct rat.) & +7.23 & +3.42 & \ensuremath{-}3.81 [\ensuremath{-}8.87, 1.45] \\
 & WebShop selection & \ensuremath{-}8.62 & \ensuremath{-}2.51 & +6.10 [\ensuremath{-}5.19, 17.66] \\
 & WebShop reward & \ensuremath{-}1.29 & \ensuremath{-}0.09 & +1.20 [\ensuremath{-}0.25, 2.77] \\
\bottomrule
\end{tabular*}
\endgroup
\end{table}

WebShop selection uses Table \ref{tab-T6}'s non-tie cohort; the reward analysis keeps the full set. Both retain hierarchical aggregation and equal task weights. These are post-hoc analyses of frozen outputs.

The logged transfer analyses and WebContrast informed development. We present the non-tie selection result alongside full-set rewards and retain unresolved-case and per-seed statistics. These transfer results use the SFT checkpoints. Appendix \ref{app-extended} describes continued GRPO training.

\subsection{Neutral-Text Control}
\label{app-8}

\emph{Construction and execution.} We evaluate the same eight final Native and PreAct models on all 500 pages. Neutral paragraphs use the previously reviewed bank of 120 language-and-writing sentences, without page facts, candidate actions, outcome evidence, or evaluator instructions. Assignment is deterministic and independent of goals, labels, candidate order, and model identity. Only current rationale spans change. Two goals, two versions, and two candidate orders give 4,000 planned inputs per model. Identical neutral inputs on 44 pages permit deduplication to 3,824 requests, which are mapped back to every planned cell, giving 30,592 requests over eight models. Deduplication does not add independent observations.

\emph{Length and scope.} Text selection minimizes word and token-count differences under both backbones. Of 2,000 rationale slots, 1,813 meet the joint $\pm 5$ words/Qwen tokens/Llama tokens criterion; all four slots satisfy it on 422 pages. This subset was identified from input lengths without using neutral-model scores. All 500 pages remain primary, with the 422-page sensitivity in Table \ref{tab-A_neutral422}. The 120-sentence bank is a bounded control for unrelated prose, not a representative sample of arbitrary irrelevant text or a pure isolation of semantic content. Controlled Aligned/Reversed/Shuffled models were not tested on neutral text.

\begin{table}[!htb]
\centering
\caption{Per-seed neutral-text control on all 500 pages. Entries are two-goal accuracies (\%).}
\label{tab-A23}
\begingroup
\setlength{\tabcolsep}{3pt}
\renewcommand{\arraystretch}{1.05}
\begin{tabular}{@{}L{0.12000\dimexpr\linewidth-10\tabcolsep\relax}C{0.15000\dimexpr\linewidth-10\tabcolsep\relax}C{0.19000\dimexpr\linewidth-10\tabcolsep\relax}C{0.18000\dimexpr\linewidth-10\tabcolsep\relax}C{0.18000\dimexpr\linewidth-10\tabcolsep\relax}C{0.18000\dimexpr\linewidth-10\tabcolsep\relax}@{}}
\toprule

\tabheader{Model} & \tabheader{Training} & \tabheader{Seed} & \tabheader{None} & \tabheader{Neutral} & \tabheader{Rationale} \\
\midrule
Qwen & Native & 20260901 & 56.40 & 49.90 & 57.10 \\
 &  & 20260917 & 56.80 & 43.10 & 52.40 \\
\addlinespace[1.5pt]
 & PreAct & 20260901 & 56.20 & 54.80 & 60.40 \\
 &  & 20260917 & 56.60 & 55.10 & 59.90 \\
\addlinespace[3pt]
Llama & Native & 20260901 & 40.40 & 24.80 & 26.90 \\
 &  & 20260917 & 37.20 & 15.80 & 22.40 \\
\addlinespace[1.5pt]
 & PreAct & 20260901 & 46.40 & 45.00 & 49.30 \\
 &  & 20260917 & 46.40 & 44.80 & 52.70 \\
\bottomrule
\end{tabular}
\endgroup

\end{table}

\begin{table}[!htb]
\centering
\caption{Length-matched neutral sensitivity on 422 pages. Differences in pp with page 95\% CI. R: real rationales; N: neutral text.}
\label{tab-A_neutral422}
\begingroup
\setlength{\tabcolsep}{3pt}
\renewcommand{\arraystretch}{1.05}
\begin{tabular}{@{}L{0.09000\dimexpr\linewidth-8\tabcolsep\relax}C{0.13000\dimexpr\linewidth-8\tabcolsep\relax}C{0.26000\dimexpr\linewidth-8\tabcolsep\relax}C{0.26000\dimexpr\linewidth-8\tabcolsep\relax}C{0.26000\dimexpr\linewidth-8\tabcolsep\relax}@{}}
\toprule

\tabheader{Model} & \tabheader{Training} & \tabheader{R$-$none} & \tabheader{R$-$N} & \tabheader{N$-$none} \\
\midrule
Qwen & Native & \ensuremath{-}1.01\newline [\ensuremath{-}3.26, 1.36] & +7.70\newline [5.27, 10.07] & \ensuremath{-}8.71\newline [\ensuremath{-}10.96, \ensuremath{-}6.40] \\
 & PreAct & +3.61\newline [1.48, 5.86] & +4.98\newline [2.84, 7.29] & \ensuremath{-}1.36\newline [\ensuremath{-}2.67, \ensuremath{-}0.06] \\
\addlinespace[3pt]
Llama & Native & \ensuremath{-}12.09\newline [\ensuremath{-}15.28, \ensuremath{-}8.89] & +4.62\newline [2.01, 7.29] & \ensuremath{-}16.71\newline [\ensuremath{-}19.61, \ensuremath{-}13.80] \\
 & PreAct & +4.80\newline [2.37, 7.29] & +6.16\newline [3.61, 8.71] & \ensuremath{-}1.36\newline [\ensuremath{-}2.90, 0.18] \\
\bottomrule
\end{tabular}
\endgroup

\end{table}

All three input conditions use the same margin rule and count unresolved or invalid choices as incorrect. Table \ref{tab-A23} reports per-seed accuracy with no rationale, neutral text and real rationales. Averaged over two seeds, real rationales outperform neutral text for both training methods on both backbones. From Native to PreAct, this advantage changes from 8.25 to 5.20 points on Qwen and from 4.35 to 6.10 on Llama. With generated verdicts, the Llama advantage changes from 7.58 to 5.95 points. Under the primary margin rule, the cost of neutral text falls on both backbones, from 10.10 to 1.45 points on Qwen and from 18.50 to 1.50 on Llama.

\subsection{External Models: Protocols, Matched Comparisons, and Strata}
\label{app-ext500}

Table \ref{tab-ext500} reports six starting-model and release pairs (four WebArbiter, two Web-Shepherd) and one standalone AgentRM. Here we add Llama-3.1-8B-Instruct as a separate text-verdict reference. These 14 configurations use 12 distinct weight sets because Qwen2.5-3B-Instruct and Qwen3-8B each serve as starting models under both family interfaces.

Each pair uses its family's scoring protocol on the same pages. WebArbiter produces a greedy pairwise verdict. Web-Shepherd forms a checklist from the goal and aggregates five feedback samples per candidate at temperature 1. Llama uses a greedy text verdict, and AgentRM uses its trained scalar reward head. We report their rationale effects separately.

For these 14 configurations, no-rationale tests remove current candidate rationales only. Two-goal accuracy, within-model rationale effects, and conditional version flips use the same page-level definitions as the main analysis, with each interface supplying its choices. Candidate-order repetitions remain attached to the same page. Invalid or unresolved choices do not receive correctness credit; version-flip coverage is shown in Table \ref{tab-A_external_full}. In particular, Web-Shepherd-3B coverage is 92.90\% for the starting model and 93.40\% for the released model.

\begin{table}[!htb]
\centering
\caption{Rationale effects and choice stability for 14 configurations on All500. Accuracies, conditional flip rates and flip coverage are percentages. Effects are in pp with 95\% page-bootstrap intervals. Qwen2.5 and Llama denote the Instruct variants.}
\label{tab-A_external_full}
\begingroup
\setlength{\tabcolsep}{1.9pt}
\renewcommand{\arraystretch}{1.05}
\begin{tabular*}{\linewidth}{@{\extracolsep{\fill}}lllrrcrr@{}}
\toprule

\tabheader{Interface} & \tabheader{Backbone} & \tabheader{Stage} & \tabheader{None} & \tabheader{With} & \tabheader{Effect [95\% CI]} & \tabheader{Flip} & \tabheader{Coverage} \\
\midrule
WebArbiter & Qwen2.5-3B & Start & 27.00 & 38.30 & +11.30 [8.05, 14.65] & 17.96 & 98.55 \\
 &  & Release & 34.70 & 20.75 & \ensuremath{-}13.95 [\ensuremath{-}16.65, \ensuremath{-}11.30] & 9.51 & 98.80 \\
\addlinespace[1.5pt]
 & Qwen3-4B & Start & 68.40 & 74.00 & +5.60 [2.90, 8.35] & 11.26 & 99.90 \\
 &  & Release & 59.80 & 52.35 & \ensuremath{-}7.45 [\ensuremath{-}10.00, \ensuremath{-}5.00] & 15.47 & 99.85 \\
\addlinespace[1.5pt]
 & Qwen2.5-7B & Start & 48.30 & 54.45 & +6.15 [3.30, 9.00] & 15.61 & 99.60 \\
 &  & Release & 50.80 & 46.45 & \ensuremath{-}4.35 [\ensuremath{-}6.90, \ensuremath{-}1.75] & 19.76 & 99.95 \\
\addlinespace[1.5pt]
 & Qwen3-8B & Start & 68.60 & 72.90 & +4.30 [1.85, 6.70] & 8.40 & 100.00 \\
 &  & Release & 63.80 & 63.75 & \ensuremath{-}0.05 [\ensuremath{-}2.70, 2.55] & 16.26 & 99.95 \\
\midrule
Web-Shepherd & Qwen2.5-3B & Start & 46.40 & 51.00 & +4.60 [0.10, 9.10] & 24.00 & 92.90 \\
 &  & Release & 45.40 & 45.40 & +0.00 [\ensuremath{-}4.30, 4.50] & 26.02 & 93.40 \\
\addlinespace[1.5pt]
 & Qwen3-8B & Start & 68.60 & 68.70 & +0.10 [\ensuremath{-}2.80, 3.00] & 10.06 & 99.40 \\
 &  & Release & 59.40 & 57.50 & \ensuremath{-}1.90 [\ensuremath{-}5.10, 1.20] & 15.62 & 99.90 \\
\midrule
Text verdict & Llama-3.1-8B & Ref. & 29.30 & 46.25 & +16.95 [14.10, 19.85] & 5.80 & 100.00 \\
AgentRM & Llama-3.1-8B & Release & 39.00 & 42.20 & +3.20 [\ensuremath{-}0.10, 6.40] & 11.28 & 96.60 \\
\bottomrule
\end{tabular*}
\endgroup

\end{table}

\begin{table}[!htb]
\centering
\caption{Release minus starting-model rationale effect (pp) under matched family interfaces. Paired 95\% intervals.}
\label{tab-A_external_pairs}
\begingroup
\setlength{\tabcolsep}{3pt}
\renewcommand{\arraystretch}{1.05}
\begin{tabular*}{\linewidth}{@{\extracolsep{\fill}}llcc@{}}
\toprule

\tabheader{Family} & \tabheader{Variant} & \tabheader{Page clustering} & \tabheader{Website clustering} \\
\midrule
WebArbiter & 3B & \ensuremath{-}25.25 [\ensuremath{-}29.55, \ensuremath{-}21.00] & \ensuremath{-}25.25 [\ensuremath{-}29.74, \ensuremath{-}20.90] \\
 & 4B-Qwen3 & \ensuremath{-}13.05 [\ensuremath{-}16.65, \ensuremath{-}9.40] & \ensuremath{-}13.05 [\ensuremath{-}16.74, \ensuremath{-}9.46] \\
 & 7B & \ensuremath{-}10.50 [\ensuremath{-}14.20, \ensuremath{-}6.80] & \ensuremath{-}10.50 [\ensuremath{-}14.65, \ensuremath{-}6.28] \\
 & 8B-Qwen3 & \ensuremath{-}4.35 [\ensuremath{-}8.00, \ensuremath{-}0.80] & \ensuremath{-}4.35 [\ensuremath{-}8.29, \ensuremath{-}0.41] \\
\midrule
Web-Shepherd & 3B & \ensuremath{-}4.60 [\ensuremath{-}10.70, 1.60] & \ensuremath{-}4.60 [\ensuremath{-}10.95, 1.73] \\
 & 8B & \ensuremath{-}2.00 [\ensuremath{-}6.20, 2.30] & \ensuremath{-}2.00 [\ensuremath{-}6.13, 1.98] \\
\bottomrule
\end{tabular*}
\endgroup

\end{table}

We use 10,000 paired page bootstrap resamples and a website-cluster sensitivity, preserving the external panel's fixed random seed. The paired quantity in Table \ref{tab-A_external_pairs} is the released model's rationale effect minus its starting model's effect, not simply their accuracy difference. All four WebArbiter contrasts are negative with page and website intervals below zero. Both Web-Shepherd point differences are negative, but their intervals include zero. AgentRM's own +3.20-point effect has a page interval [-0.10, 6.40], so it is not evidence of a guaranteed benefit for models trained outside Collection.

Tables \ref{tab-A_external_core300} and \ref{tab-A_external_hard200} report the same 14 configurations separately on Core300 and Hard200. Different difficulty and rationale-version construction can change both accuracy and rationale effects. Low flip rates should not be read alone: WebArbiter-3B's released model flips less than its starting model while deriving substantially less benefit from the same rationales. Finally, public releases differ from their starting models in data, objectives, and other training choices. This panel establishes behavioral contrasts; the controlled assignment experiment, not the public-model comparison alone, isolates the training association.

\begin{table}[!htb]
\centering
\caption{Rationale effects and choice stability on Core300 for the 14 configurations in Table \ref{tab-A_external_full}, using the same units and page-bootstrap intervals. Qwen2.5 and Llama denote the Instruct variants.}
\label{tab-A_external_core300}
\begingroup
\setlength{\tabcolsep}{1.9pt}
\renewcommand{\arraystretch}{1.05}
\begin{tabular*}{\linewidth}{@{\extracolsep{\fill}}lllrrcrr@{}}
\toprule

\tabheader{Interface} & \tabheader{Backbone} & \tabheader{Stage} & \tabheader{None} & \tabheader{With} & \tabheader{Effect [95\% CI]} & \tabheader{Flip} & \tabheader{Coverage} \\
\midrule
WebArbiter & Qwen2.5-3B & Start & 38.67 & 57.50 & +18.83 [14.08, 23.67] & 16.25 & 99.50 \\
 &  & Release & 51.00 & 33.58 & \ensuremath{-}17.42 [\ensuremath{-}21.42, \ensuremath{-}13.42] & 12.93 & 99.25 \\
\addlinespace[1.5pt]
 & Qwen3-4B & Start & 88.50 & 96.58 & +8.08 [5.42, 10.83] & 1.83 & 100.00 \\
 &  & Release & 85.83 & 79.50 & \ensuremath{-}6.33 [\ensuremath{-}9.42, \ensuremath{-}3.25] & 13.92 & 100.00 \\
\addlinespace[1.5pt]
 & Qwen2.5-7B & Start & 71.17 & 80.08 & +8.92 [5.08, 12.83] & 8.21 & 99.50 \\
 &  & Release & 74.83 & 68.08 & \ensuremath{-}6.75 [\ensuremath{-}10.00, \ensuremath{-}3.42] & 16.58 & 100.00 \\
\addlinespace[1.5pt]
 & Qwen3-8B & Start & 93.83 & 97.42 & +3.58 [1.58, 5.58] & 1.33 & 100.00 \\
 &  & Release & 90.67 & 89.33 & \ensuremath{-}1.33 [\ensuremath{-}4.00, 1.42] & 8.25 & 100.00 \\
\midrule
Web-Shepherd & Qwen2.5-3B & Start & 63.00 & 72.67 & +9.67 [3.83, 15.50] & 13.58 & 94.50 \\
 &  & Release & 61.67 & 61.33 & \ensuremath{-}0.33 [\ensuremath{-}6.17, 5.67] & 19.32 & 93.17 \\
\addlinespace[1.5pt]
 & Qwen3-8B & Start & 94.33 & 96.50 & +2.17 [\ensuremath{-}0.17, 4.67] & 1.83 & 100.00 \\
 &  & Release & 86.33 & 86.00 & \ensuremath{-}0.33 [\ensuremath{-}3.50, 2.83] & 7.85 & 99.83 \\
\midrule
Text verdict & Llama-3.1-8B & Ref. & 48.33 & 74.17 & +25.83 [21.50, 30.25] & 4.75 & 100.00 \\
AgentRM & Llama-3.1-8B & Release & 61.00 & 66.83 & +5.83 [1.17, 10.50] & 6.14 & 97.67 \\
\bottomrule
\end{tabular*}
\endgroup

\end{table}

\begin{table}[!htb]
\centering
\caption{Rationale effects and choice stability on Hard200 for the 14 configurations in Table \ref{tab-A_external_full}, using the same units and page-bootstrap intervals. Qwen2.5 and Llama denote the Instruct variants.}
\label{tab-A_external_hard200}
\begingroup
\setlength{\tabcolsep}{1.9pt}
\renewcommand{\arraystretch}{1.05}
\begin{tabular*}{\linewidth}{@{\extracolsep{\fill}}lllrrcrr@{}}
\toprule

\tabheader{Interface} & \tabheader{Backbone} & \tabheader{Stage} & \tabheader{None} & \tabheader{With} & \tabheader{Effect [95\% CI]} & \tabheader{Flip} & \tabheader{Coverage} \\
\midrule
WebArbiter & Qwen2.5-3B & Start & 9.50 & 9.50 & +0.00 [\ensuremath{-}3.62, 3.50] & 20.59 & 97.12 \\
 &  & Release & 10.25 & 1.50 & \ensuremath{-}8.75 [\ensuremath{-}11.75, \ensuremath{-}5.88] & 4.33 & 98.12 \\
\addlinespace[1.5pt]
 & Qwen3-4B & Start & 38.25 & 40.12 & +1.88 [\ensuremath{-}3.62, 7.00] & 25.44 & 99.75 \\
 &  & Release & 20.75 & 11.62 & \ensuremath{-}9.12 [\ensuremath{-}13.38, \ensuremath{-}4.88] & 17.82 & 99.62 \\
\addlinespace[1.5pt]
 & Qwen2.5-7B & Start & 14.00 & 16.00 & +2.00 [\ensuremath{-}2.12, 5.88] & 26.69 & 99.75 \\
 &  & Release & 14.75 & 14.00 & \ensuremath{-}0.75 [\ensuremath{-}4.87, 3.38] & 24.53 & 99.88 \\
\addlinespace[1.5pt]
 & Qwen3-8B & Start & 30.75 & 36.12 & +5.38 [0.00, 10.88] & 19.00 & 100.00 \\
 &  & Release & 23.50 & 25.37 & +1.88 [\ensuremath{-}3.25, 7.13] & 28.29 & 99.88 \\
\midrule
Web-Shepherd & Qwen2.5-3B & Start & 21.50 & 18.50 & \ensuremath{-}3.00 [\ensuremath{-}10.00, 3.75] & 40.33 & 90.50 \\
 &  & Release & 21.00 & 21.50 & +0.50 [\ensuremath{-}6.25, 7.00] & 36.00 & 93.75 \\
\addlinespace[1.5pt]
 & Qwen3-8B & Start & 30.00 & 27.00 & \ensuremath{-}3.00 [\ensuremath{-}9.00, 3.25] & 22.59 & 98.50 \\
 &  & Release & 19.00 & 14.75 & \ensuremath{-}4.25 [\ensuremath{-}10.50, 2.25] & 27.25 & 100.00 \\
\midrule
Text verdict & Llama-3.1-8B & Ref. & 0.75 & 4.38 & +3.62 [1.88, 5.50] & 7.38 & 100.00 \\
AgentRM & Llama-3.1-8B & Release & 6.00 & 5.25 & \ensuremath{-}0.75 [\ensuremath{-}5.00, 3.25] & 19.21 & 95.00 \\
\bottomrule
\end{tabular*}
\endgroup

\end{table}
\clearpage

\subsection{Construction Ablations, Training Seeds and Continued Optimization}
\label{app-extended}

The arms share states, actions, labels, seeds and update budgets (Tables \ref{tab-ablation-full} and \ref{tab-ablation-ci}). A and B use \nolinkurl{qwen3.8-max-0902}. In A, access to pre-execution information is symmetric. B reuses A's rejected rationales verbatim. Providing the observed successor only for preferred rationales also introduces label-correlated wording. C retains A's information policy and changes both the teacher (\nolinkurl{gpt-6.1-sol}) and its prompt. Raw and Full use the PreAct rationales before and after factual review. A and B were regenerated for this comparison with targeted corrections to known errors.

\input{tables/ablation-full.tex}

\input{tables/ablation-ci.tex}

The five-seed experiment includes the two original training seeds. The 2,048-state runs double the updates. For the 1,024 appended states, \nolinkurl{qwen3.8-max-0902} generates and fact-checks rationales and \nolinkurl{qwen3.7-max} reviews them. Tables \ref{tab-seed-all} and \ref{tab-seed-core} report individual runs. The SD in Table \ref{tab-seed-diff} is the sample standard deviation across seeds of the PreAct-minus-Native difference in rationale effect. At 1,024 states the All500 rationale-effect difference favors PreAct in four of five Llama seeds, although the rationale effect within PreAct is positive in all five.

\input{tables/seed-all.tex}

\input{tables/seed-core.tex}
\FloatBarrier

\input{tables/seed-diff.tex}

We evaluated the fixed Llama PreAct checkpoints on all three input conditions. Mean accuracy over the two seeds was higher with real rationales than with either control at 64, 128 and 192 updates (Table \ref{tab-neutral-steps}).

\input{tables/neutral-steps.tex}

We continued one Qwen3-8B PreAct SFT checkpoint using GRPO (\citealp{shao2024deepseekmath}). The SFT starting point used 1,024 states and 192 updates. GRPO used 516 distinct states with replay and both candidate orders, seven samples per prompt, a binary reward for the correct verdict and a learning rate of $1.75\times10^{-6}$. We evaluated 28, 56 and 84 optimizer updates (Table \ref{tab-grpo}). Relative to its own SFT starting point, the fixed final checkpoint gained 1.20 points on All500 (paired 95\% page interval [\ensuremath{-}0.20, +2.60]).

\begin{table}[!htbp]
\centering
\caption{Qwen3-8B PreAct after SFT and continued GRPO (one training seed). Two-goal accuracy (\%) uses fixed test rationales and verdict margins averaged over both candidate orders. Changes (pp) are relative to the SFT checkpoint re-evaluated after merging its LoRA adapter.}
\label{tab-grpo}
\begingroup
\setlength{\tabcolsep}{3pt}
\renewcommand{\arraystretch}{1.03}
\begin{tabular*}{\linewidth}{@{\extracolsep{\fill}}lrrrrr@{}}
\toprule
\tabheader{Checkpoint} & \tabheader{GRPO updates} & \textbf{Core300} & \textbf{Change} & \textbf{All500} & \textbf{Change} \\
\midrule
PreAct SFT & --- & 94.33 & --- & 60.60 & --- \\
\addlinespace[3pt]
SFT + GRPO & 28 & 94.83 & +0.50 & 61.50 & +0.90 \\
 & 56 & 95.00 & +0.67 & \textbf{62.00} & \textbf{+1.40} \\
 & 84 & \textbf{95.17} & \textbf{+0.83} & 61.80 & +1.20 \\
\bottomrule
\end{tabular*}
\endgroup
\end{table}

\FloatBarrier

\subsection{Reproducibility and Resource Scope}
\label{app-9}

PreAct v1.0.0 provides MIT-licensed code for rationale reconstruction, training and evaluation. The experiment guide covers required inputs and the closed-loop WebShop reference implementation.

The separate WebContrast v1.0.0 release includes annotations for all 500 pages (CC BY 4.0), scoring tools (MIT) and Qwen3-8B PreAct predictions for offline rescoring. For new evaluations, the tools reconstruct and verify page observations locally from Mind2Web.

The release lists checksums for the public files. The SHA-256 digest of our internal evaluation file is \nolinkurl{8b88ce9c1bf5cecfae68b77a96773f1e3efa3e7b847f1c3647ad112d6eb01d08}.

\end{document}